\documentclass[10pt,twocolumn,letterpaper]{article}
\PassOptionsToPackage{table}{xcolor}
\usepackage[pagenumbers]{cvpr}
\usepackage[T1]{fontenc}
\usepackage{nicefrac}
\usepackage{microtype}

\newtoggle{sharedbibliography}

\newtoggle{showllmusage}
\toggletrue{showllmusage}

\newcommand{\ours}{Uni3D}

\definecolor{first}{rgb}{1.0,0.83,0.3}
\definecolor{second}{rgb}{1.0,0.93,0.7}
\newcommand{\first}{\cellcolor{first}\bfseries}
\newcommand{\second}{\cellcolor{second}}

\definecolor{cvprblue}{rgb}{0.21,0.49,0.74}
\usepackage[pagebackref,breaklinks,colorlinks,allcolors=cvprblue]{hyperref}

\toggletrue{sharedbibliography}
\togglefalse{showllmusage}
\hypersetup{hypertexnames=false}

\def\confName{CVPR}
\def\confYear{2027}
\title{Unified Multi-view Reconstruction and View Synthesis \\
for Scalable Visual Geometry Learning}
\author{Anonymous Authors}

\author{Hanzhe Hu \qquad Shubham Tulsiani\\
Carnegie Mellon University\\[3pt]
{\small\url{https://uni3d-proj.github.io}}}

\begin{document}
\maketitle
\begin{abstract}
    Multi-view visual geometry learning has made rapid progress, but its scalability remains limited by supervision. State-of-the-art reconstruction models typically rely on datasets with geometry and camera annotations, which are costly to obtain, while novel-view synthesis models similarly require calibrated multi-view data, restricting their ability to learn from raw video collections. We present \ours, a unified multi-view reconstruction and view synthesis framework for scalable visual geometry learning. \ours ~unifies these two tasks in a single model: a shared visual backbone produces per-view geometry tokens and learnable camera tokens, which are decoded by point and camera heads when 3D supervision is available, and consumed by the view synthesis branch when only video is available. An asymmetric attention mask routes information from reference views to target views, enabling the synthesis branch to be conditioned on cameras predicted by the reconstructor itself. Uni3D can therefore be trained jointly on labeled multi-view reconstruction datasets and unlabeled videos without camera annotations. Experiments show that unified training improves both reconstruction and novel-view synthesis over task-specific models, and that unlabeled videos provide effective supervision for scaling visual geometry learning.
\end{abstract}

\vspace{-1em}
\section{Introduction}

The ability to understand the underlying 3D structure from multi-view input is the cornerstone of two canonical tasks in 3D vision: \emph{reconstruction} -- inferring explicit geometry and cameras from input images, and \emph{view synthesis} -- synthesizing images from novel query viewpoints. While we have seen impressive recent advances in both of these tasks using large-scale multi-view models, their scalability remains fundamentally constrained by supervision. For example, current reconstruction systems~\cite{wang2025vggt,wang2025pi,lin2025depth} rely on known geometry as the supervisory signal for learning, which can be expensive to obtain and difficult to scale across diverse real-world scenes. While novel-view synthesis models~\cite{jin2024lvsm,zhou2025stable,hong2023lrm, zhang2024gs, chen2024mvsplat} can derive supervision via image reconstruction, they still require calibrated multi-view data to obtain camera parameters for target-view conditioning.

\begin{figure*}[t]
    \centering
    \includegraphics[width=1.0\linewidth]{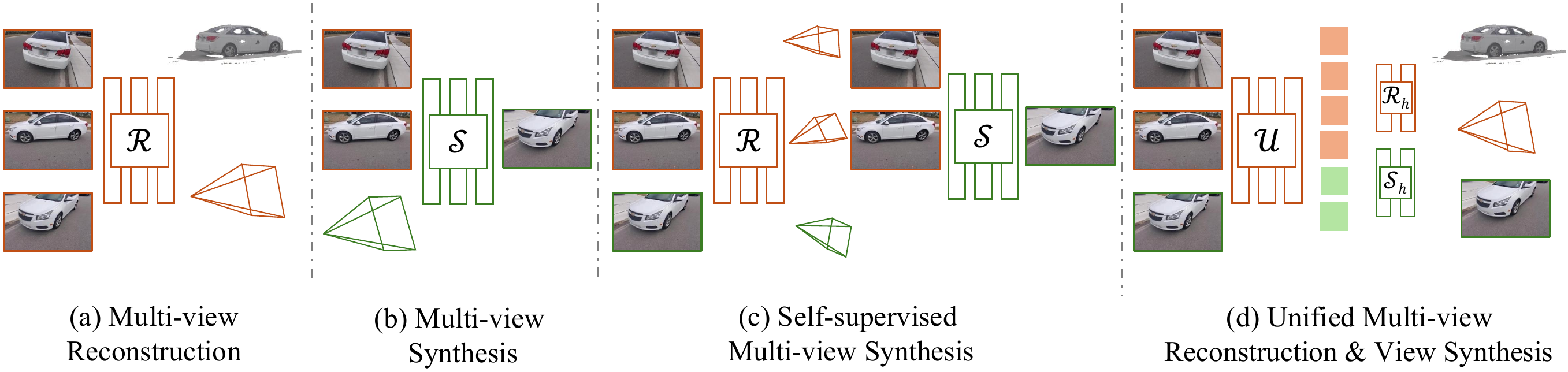}
    \caption{Existing paradigms for multi-view reconstruction and view synthesis methods. (a) Feed-forward multi-view reconstruction models $\mathcal{R}$ predict per-view geometry and cameras from images. (b) Multi-view synthesis models $\mathcal{S}$ render novel views from images and known target cameras. (c) Self-supervised multi-view synthesis models predict cameras internally and render novel views. (d) \ours{} unifies reconstruction and view synthesis in a single model $\mathcal{U}$ that produces a shared multi-view representation, decoded by reconstruction and view-synthesis heads $\mathcal{R}_h$ and $\mathcal{S}_h$ to produce geometry, cameras and novel views. \ours{} uses self-supervised view synthesis on unlabeled videos to improve reconstruction through the shared representation.}
    \label{fig:teaser}
    \vspace{-1em}
    \end{figure*}

We seek to develop a framework that overcomes this supervision bottleneck. We build on the insight that the paucity of supervisory signal for the two tasks of reconstruction and view synthesis can be alleviated by one another, allowing learning from unlabeled data! Specifically, while learning view synthesis requires knowing the camera poses for images, this is exactly what the task of reconstruction can provide as an output. Conversely, while the task of reconstruction typically relies on explicit geometric supervision, view synthesis of unseen target views can provide implicit auxiliary learning signal. Indeed, RayZer~\cite{jiang2025rayzer} recently leveraged this synergy for learning self-supervised view synthesis and pose estimation. However, it does not explicitly infer geometry or leverage 3D and camera supervision when available. Moreover, RayZer learns \emph{separate} models for these tasks, thus limiting the effect of implicit supervision from view synthesis for improving geometric understanding.

In this work, we present \ours, a unified model for multi-view reconstruction and novel-view synthesis that can leverage both annotated 3D data and unlabeled videos for training. \ours ~employs a shared multi-view encoder that processes reference and target views jointly, producing per-view geometry tokens and learnable camera tokens through alternating local and global attention layers. The reference-view geometry and camera tokens are decoded by a `reconstruction branch' to obtain corresponding pointmaps and camera predictions which can be directly supervised by 3D labels when available. The view-synthesis branch takes the reference-view geometry tokens as scene content and the target-view cameras as the viewpoint specification, and synthesizes the corresponding target images. To avoid information leakage, we introduce an asymmetric multi-view attention mask that prevents reference-view tokens from attending to target-view tokens, ensuring that reconstruction is performed only from the reference observations while allowing the target-view tokens to infer cameras in a shared coordinate system. Our design yields two benefits: a) the synthesis decoder does not require externally provided camera annotations as its camera condition is predicted by the reconstruction model itself, and b) the task of novel view synthesis provides implicit supervision to the reference-view geometry tokens used as context.  Together, these allow \ours{} to train a single model for both reconstruction and view synthesis while leveraging labeled multi-view reconstruction datasets as well as unlabeled videos without camera or geometry annotations.

We first validate \ours{} in a controlled setting where we show that, even without additional unlabeled data, the unified training for reconstruction and view synthesis benefits both tasks. More importantly, we also demonstrate that the unified framework provides a pathway for scalably leveraging unlabeled data and that performance on both tasks monotonically increases with this additional supervision. We also show how existing pre-trained large models for reconstruction and view synthesis can be incorporated in the \ours{} framework and be further improved via self-supervised (and supervised) finetuning. We believe \ours{} represents a step toward scaling 3D vision beyond the limits of annotated data, by showing that reconstruction and view synthesis are not just compatible tasks but mutually beneficial ones whose unification opens the door to learning from the abundance of unlabeled videos.

\section{Related Work}

\subsection{Visual Geometry Learning}
Recovering 3D structure from images has traditionally relied on
multi-stage pipelines built around structure-from-motion
(SfM)~\cite{hartley2003multiple,ozyecsil2017survey,schonberger2016structure} and multi-view stereo (MVS)~\cite{furukawa2015multi,schonberger2016pixelwise,yariv2020multiview}. These methods produce accurate geometry on cooperative scenes
but depend on reliable feature matching and are sensitive to
texture and occlusion. Recent feed-forward models simplify this
pipeline: DUSt3R~\cite{wang2024dust3r} and MASt3R~\cite{leroy2024grounding} regress dense pointmaps from image pairs, while VGGT~\cite{wang2025vggt}, $\pi^3$~\cite{wang2025pi}, and Depth Anything 3~\cite{lin2025depth} extend geometry prediction to many-view inputs. Their reliance on geometry or camera annotations limits the available training data.
DepthSplat~\cite{xu2025depthsplat} connects depth estimation and
Gaussian splatting, showing that depth improves rendering and
rendering supervision improves depth learning.
These models have achieved strong results across reconstruction benchmarks, but they all depend
on datasets with 3D or camera annotations, which are typically obtained through SfM/MVS itself,
which limits the data they can be trained on and, consequently, how far they can scale.
\subsection{Generalizable View Synthesis}
Generalizable view synthesis aims to render novel views of unseen scenes without per-scene optimization. PixelNeRF~\cite{yu2021pixelnerf} and IBRNet~\cite{wang2021ibrnet} condition a NeRF-style renderer on image features, while SRT~\cite{sajjadi2022scene} introduced a transformer-based scene representation. Sparse-view Gaussian splatting methods, including pixelSplat~\cite{charatan2024pixelsplat} and MVSplat~\cite{chen2024mvsplat}, regress 3D Gaussians from a few input views. LRM~\cite{hong2023lrm}, GS-LRM~\cite{zhang2024gs},
and LVSM~\cite{jin2024lvsm} further scale feed-forward scene reconstruction or direct image synthesis using calibrated training data. More recent methods accept unposed inputs: AnySplat~\cite{jiang2025anysplat} predicts cameras and Gaussians using geometric distillation from a pretrained reconstructor, while YoNoSplat~\cite{ye2026yonosplat} supports both supplied and predicted camera information but uses camera supervision during training.
RnG~\cite{xiang2026rng}
integrates reconstruction and novel-view RGBD synthesis in a shared transformer
with causal attention, trained with camera and point-map supervision.
These methods all assume that training data comes with calibrated
camera poses, which restricts their training corpora to datasets where SfM has been run successfully.
\subsection{Self-supervised Novel-view Synthesis}
A separate line of work removes the requirement for camera supervision.
MonoNeRF~\cite{tian2023mononerf} and RUST~\cite{sajjadi2023rust} learn neural
scene representations from videos with implicit pose handling.
RayZer~\cite{jiang2025rayzer} scales this approach to transformer-based view
synthesis from unposed, uncalibrated images using self-predicted cameras.
WildRayZer~\cite{chen2026wildrayzer} extends this paradigm to dynamic scenes.
RayDer~\cite{prestel2026rayder} consolidates camera estimation and rendering into a shared backbone and uses dynamic-state conditioning with dropout to support training on real-world videos.
E-RayZer~\cite{zhao2025rayzer} learns explicit Gaussian geometry and spatial representations through self-supervised reconstruction.
NAS3R~\cite{huang2026nas3r} predicts cameras and Gaussians with a shared backbone and masked attention, learning through differentiable rendering without ground-truth annotations.
IRIS~\cite{li2026iris} uses a shared encoder and a latent neural field queried under self-predicted cameras.
Our work is inspired by
these observations but differs in its goal and formulation: rather than focusing only on self-supervised
view synthesis and learning separate models for pose estimation and view synthesis, we unify supervised
multi-view reconstruction and camera-free view synthesis in a single model. This allows labeled
3D data and unlabeled videos to be used jointly, with reconstruction providing learned camera
conditioning for view synthesis and view synthesis providing scalable supervision for geometry learning.

\section{Method}

We present \ours, a unified model for multi-view reconstruction and view synthesis. Section~\ref{prelim} reviews the two lines of work \ours~builds on. Section~\ref{sec_overview} introduces the overall architecture: a shared multi-view backbone feeding a reconstructor and a synthesis decoder. Section~\ref{sec:unlab} introduces a reconstruction-conditioned view synthesis paradigm with an asymmetric attention mechanism, which together enable self-supervised learning on unlabeled data. Section~\ref{sec_loss} describes the training objective.

\subsection{Preliminaries}
\label{prelim}

\paragraph{Multi-View Reconstruction.}
Given $N$ input images $\{I_i\}_{i=1}^{N}$, a feed-forward multi-view reconstruction model predicts per-view geometry (point maps or depth) and camera parameters in a single forward pass.
VGGT~\cite{wang2025vggt} generalized to many views with a transformer that produces depth, point maps, cameras, and tracking from $N$ images jointly; $\pi^3$~\cite{wang2025pi} avoided the brittle choice of a reference coordinate frame by predicting affine-invariant cameras and scale-invariant local point maps, yielding a permutation-equivariant formulation. Depth Anything 3~\cite{lin2025depth} further introduced alternating local and global attention layers inside a backbone for efficient multi-view processing.

 We adopt the same task formulation and use a DINOv2 backbone with the alternating local--global attention scheme of Depth Anything 3, and follow $\pi^3$'s affine-invariant camera and scale-invariant local point map parameterization.  %

\vspace{-1em}
\paragraph{Multi-View Synthesis.}
Given a set of reference views with known cameras and desired target cameras, a feed-forward NVS model directly predicts the images under target views. LVSM~\cite{jin2024lvsm} instantiates this with a transformer that takes patchified reference images concatenated with their Plücker ray embeddings as input tokens, and target-view Plücker rays as query tokens; a single forward pass through the transformer produces output tokens that are linearly decoded into target-view pixels, without any explicit 3D representation or volumetric rendering. %

\begin{figure*}[t]
    \centering
    \includegraphics[width=1.0\linewidth]{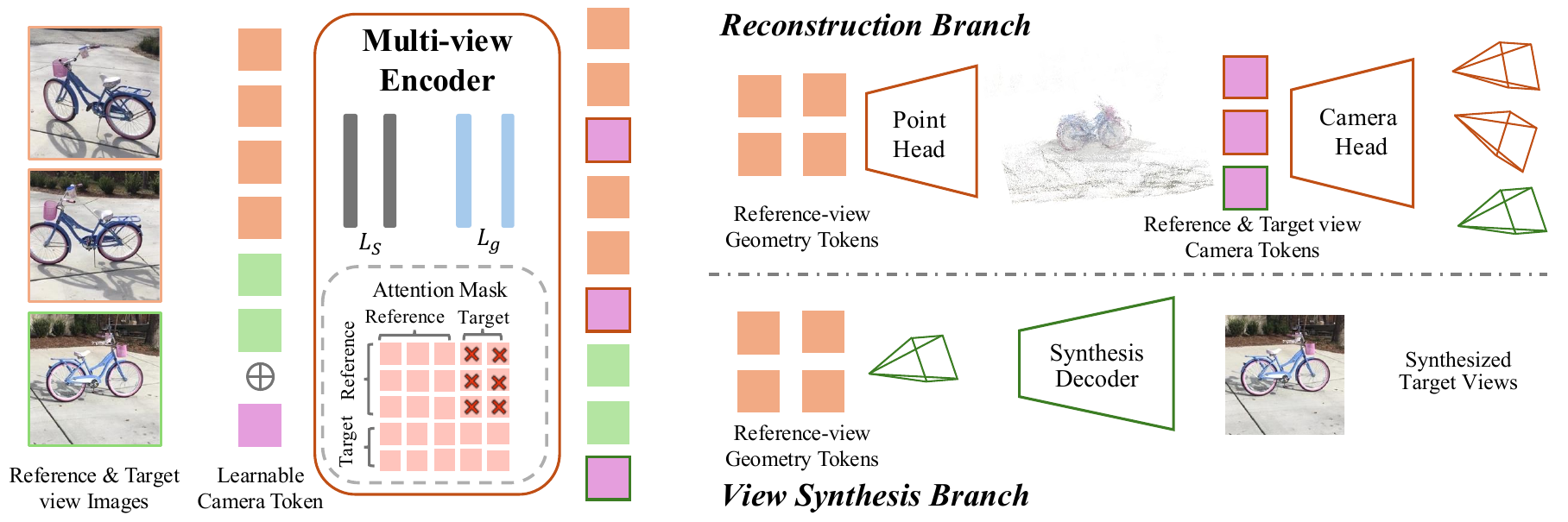}
    \caption{\textbf{Overview of \ours}. Reference and target view images are patchified and jointly processed by the shared multi-view encoder to produce the per-view geometry tokens and camera tokens. Inside the encoder, the asymmetric mask ensures that the reference-view tokens cannot attend to target-view ones. The Reconstruction Branch decodes the reference-view geometry tokens into a point map via the point head, and decodes both reference- and target-view camera tokens into camera poses via the camera head. The View Synthesis Branch synthesizes the target-view images from the reference-view geometry tokens, conditioned on the predicted target-view cameras. }
    \label{overview}
    \vspace{-1em}
    \end{figure*}

\subsection{Unified Reconstruction and View Synthesis}
\label{sec_overview}
\ours ~unifies multi-view reconstruction and view synthesis in a single framework. Figure~\ref{overview} provides a high-level overview. The model has three components: a shared multi-view backbone $f_B$, a reconstructor head $f_R$, and a synthesis head $f_S$. The backbone produces per-view tokens consumed by both heads. Each head is responsible for one task.

\vspace{-1em}
\paragraph{Problem Setup. }
The input is a set of $N$ images
$\{I_i\}_{i=1}^{N}$ of a static scene, partitioned into $N_{ref}$ reference views and $N_{tgt}$ target views.
For multi-view reconstruction, the reconstructor $f_R$ predicts a per-view dense point map $p_i$ and per-view camera $\pi_i$ for each reference view.
For multi-view synthesis, the synthesis decoder $f_S$ predicts the target-view images $\{\hat{I_j}\}_{j=1}^{N_{tgt}}$.

\vspace{-1em}
\paragraph{Shared Multi-view Encoder. }
Given $N$ input images partitioned into $N_{ref}$ reference views and $N_{tgt}$ target views, all views are patchified into image tokens; a learnable camera token is appended to each view to provide a single per-view slot for camera information. The full sequence including reference image tokens, target image tokens, and per-view camera tokens is processed by a DINOv2-initialized Transformer with alternating local and global attention layers, following the architecture of Depth Anything 3~\cite{lin2025depth}. For each reference view, the backbone produces a set of patch-level \emph{geometry tokens} $g_i \in \mathbb{R}^{P \times d}$ and a single learnable \emph{camera token} $c_i \in \mathbb{R}^{d}$.  %

\vspace{-1em}
\paragraph{Reconstructor Branch. }
The reconstructor decodes the reference-view outputs of the backbone into explicit 3D predictions. A point prediction head maps each reference-view geometry token $g_i$ to a per-view local point map $p_i$, and a camera prediction head maps each reference camera token $c_i$ to an affine-invariant camera $\pi_i$, following the output parameterization of $\pi^3$~\cite{wang2025pi}. We supervise both heads with the corresponding local point map and camera losses on the reference views.

\vspace{-1em}
\paragraph{View Synthesis Branch. }
The synthesis decoder decodes the target views by synthesizing their images from reference-view geometric information and target-view camera conditions. Specifically, it consumes reference-view geometry tokens $\{g_i\}_{i=1}^{N_{ref}}$ as scene representation, together with target-view cameras $\{\pi_j\}_{j=1}^{N_{tgt}}$ as viewpoint specification, and predicts the target-view images $\{\hat{I_j}\}_{j=1}^{N_{tgt}}$. We supervise the synthesis decoder with a photometric loss against the ground-truth target frames.

This factorization reflects the core principle of \ours{}: reconstruction supervises the reference-side outputs of the backbone, while view synthesis supervises the target-side outputs. Both heads read from the shared representation, so any improvement to the backbone propagates to both tasks.

\subsection{Self-Supervised Learning on Unlabeled Data}
\label{sec:unlab}
The unified architecture discussed above can in principle be trained jointly with reconstruction and synthesis losses, but on its own it does not yet enable training on unlabeled video. The synthesis decoder follows the standard view-synthesis interface and expects ground-truth target cameras, which raw video does not provide. And even given predicted cameras, a freely-attending shared backbone can collapse the synthesis task into a degenerate shortcut. Two design choices, applied together, remove both obstacles: a reconstruction-conditioned view synthesis scheme that lets the synthesis decoder be driven by cameras predicted by the model itself, and an asymmetric attention mask that prevents target-frame content from entering the reference representation. Together they unlock training on raw video without camera labels.

\vspace{-1em}
\paragraph{Reconstruction-conditioned View Synthesis. }
\ours ~replaces external camera conditioning with learned camera conditioning. Instead of providing ground-truth target cameras to the synthesis decoder, we use the predicted target-view cameras as the condition. In particular, the camera head in the reconstructor branch takes the per-view camera tokens $c_i$ output by the shared backbone, and predicts per-view cameras $\pi_i$. Then we use these predicted target-view cameras as the view condition to our synthesis decoder. In general, the reference-view geometry tokens provide scene information, while the target-view cameras specify the desired viewpoint. The synthesis branch therefore predicts:
$
\{\hat{I}_j\}_{j=1}^{N_\text{tgt}} = f_\text{S}\!\left(\{g_i\}_{i=1}^{N_\text{ref}},\, \{\pi_j\}_{j=1}^{N_\text{tgt}}\right).
$
This learned camera interface is the bridge between reconstruction and view synthesis. The reconstruction branch teaches the backbone to produce camera tokens that are geometrically meaningful when camera supervision is available. The synthesis branch then uses the cameras decoded from these tokens as conditioning for target-view synthesis. As a result, videos without camera labels can still be used for training: the observed target image provides the supervision signal, while the model internally infers the camera condition for its synthesis.

Compared with a standard LVSM-style synthesis decoder, the scene representation in our synthesis branch is not formed directly from raw reference image tokens alone, but from reference-view geometry tokens produced by the shared visual geometry backbone. And the target camera condition is not given as an external input, but is predicted by the same backbone. This encourages the model to align its camera representation with both explicit reconstruction supervision and view synthesis supervision.

\begin{figure*}[t]
    \centering
    \begin{minipage}{0.95\linewidth}
    \centering
    \includegraphics[width=\linewidth]{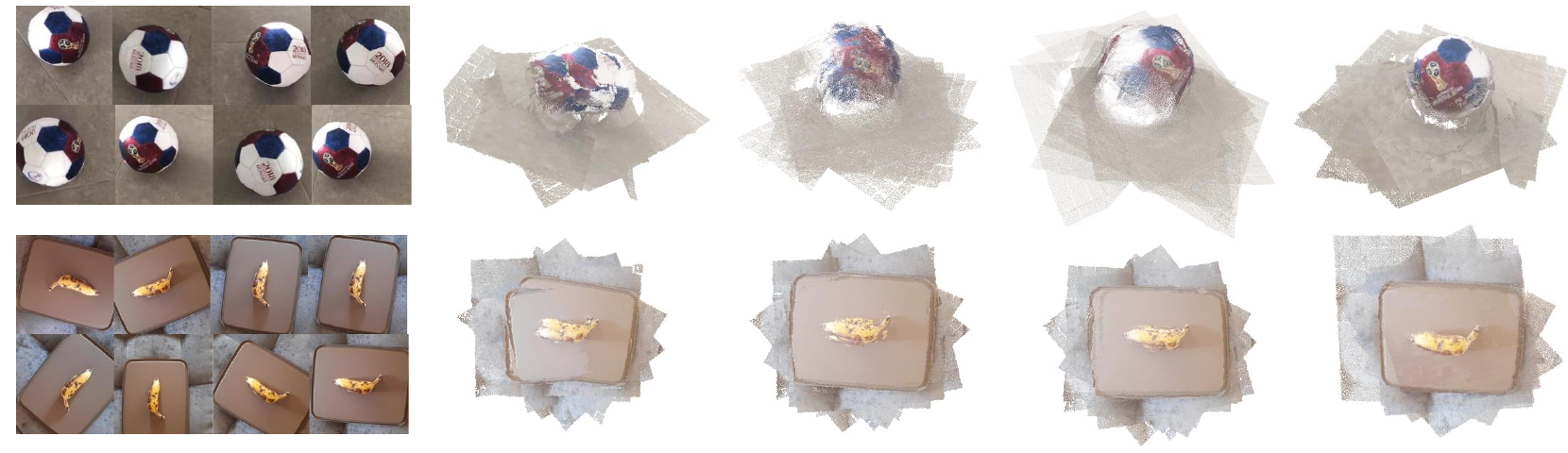}\par
    \vspace{2pt}
    {\fontsize{7.5}{8.5}\selectfont %
    \makebox[\linewidth][l]{%
        \hspace*{0.136\linewidth}%
        \makebox[0pt][c]{\parbox[t]{0.19\linewidth}{\centering Input Images}}%
        \hspace*{0.233\linewidth}%
        \makebox[0pt][c]{\parbox[t]{0.19\linewidth}{\centering Reconstructor\\Only}}%
        \hspace*{0.183\linewidth}%
        \makebox[0pt][c]{\parbox[t]{0.19\linewidth}{\centering Unified Model}}%
        \hspace*{0.178\linewidth}%
        \makebox[0pt][c]{\parbox[t]{0.19\linewidth}{\centering Unified Model\\+ MVImgNet* (1/2)}}%
        \hspace*{0.184\linewidth}%
        \makebox[0pt][c]{\parbox[t]{0.19\linewidth}{\centering Unified Model\\+ MVImgNet*}}%
    }\par}
    \end{minipage}
    \caption{\textbf{Unification Improves Reconstruction}. Compared with the reconstructor-only baseline, the unified model can refine the geometry reconstruction quality. }
    \label{fig:abla_recon}
    \vspace{-1em}
    \end{figure*}

\vspace{-1.5em}
\paragraph{Asymmetric Multi-View Attention. }
A shared backbone where reference and target tokens attend freely is incompatible with our objective: reference geometry tokens would absorb content directly from target frames, letting the synthesis decoder reconstruct targets without ever using the predicted camera tokens. View synthesis would become trivial at training time.

We address this with an asymmetric attention mask applied within the global-attention layers of $f_B$. Let $\mathcal{T}_\text{ref}$ and $\mathcal{T}_\text{tgt}$ denote the sets of all tokens belonging to reference and target views, respectively (patch tokens and camera tokens alike). The mask permits attention from any token to a reference token, but blocks attention from a reference token to a target token:
\begin{equation}
M(i, j) =
\begin{cases}
0 & \text{if } i \in \mathcal{T}_\text{ref} \text{ and } j \in \mathcal{T}_\text{tgt}, \\
1 & \text{otherwise}.
\end{cases}
\end{equation}
Now the reference geometry tokens are computed using only the reference frames, so the synthesis task remains non-trivial: the synthesis decoder cannot solve it by routing target-frame content through the reference stream. With target-view tokens attending to reference-view tokens, the learned camera tokens are in the same latent space, making the predicted reference and target cameras meaningful.

\vspace{-1em}
\paragraph{Self-supervised training on raw video. } The two mechanisms together remove the dependency on camera annotations. Given any video sequence, we partition the frames into reference and target views, run the shared backbone, and supervise the synthesis decoder with the rendering loss against the held-out target frames.
To accommodate dynamic content, we follow RayDer~\cite{prestel2026rayder} and add a per-view state token whose backbone output is mapped to a 256-dimensional dynamic state. The target state is projected into an additional token in the synthesis decoder alongside the predicted camera conditioning, providing a separate channel for time-varying content. During training, each target state is replaced with zeros with probability $0.5$. At inference, we set it to zero to retain the static-scene view-synthesis interface. This extension uses the same rendering loss and requires no motion annotations.

\begin{figure*}[t]
    \centering
    \begin{minipage}{1\linewidth}
    \centering
    \includegraphics[width=\linewidth,clip]{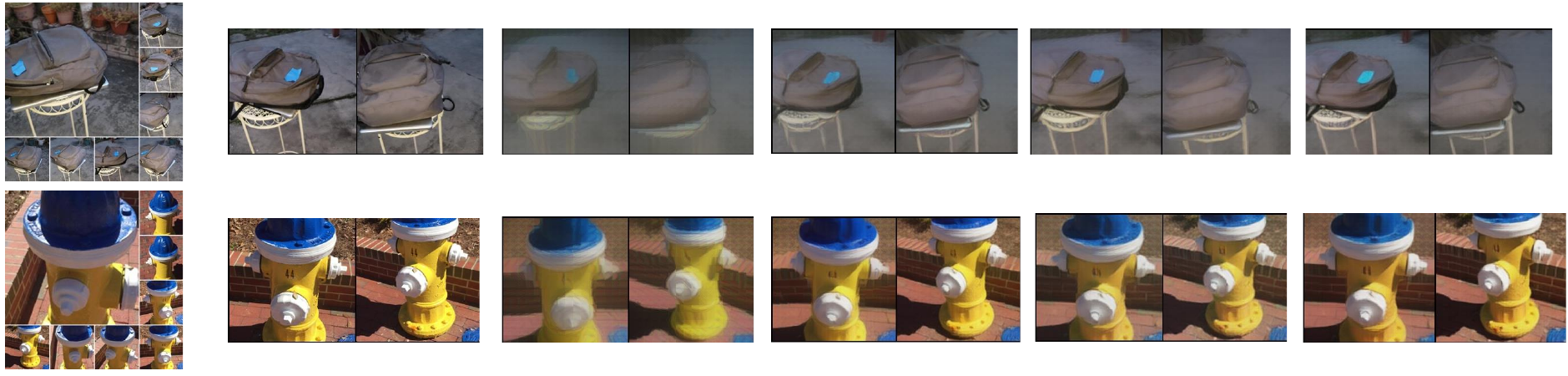}\par
    \vspace{2pt}
    {\fontsize{7.5}{8.5}\selectfont %
    \makebox[\linewidth][l]{%
        \hspace*{0.0600\linewidth}%
        \makebox[0pt][c]{\parbox[t]{0.17\linewidth}{\centering Input Images}}%
        \hspace*{0.1663\linewidth}%
        \makebox[0pt][c]{\parbox[t]{0.17\linewidth}{\centering Ground-Truth}}%
        \hspace*{0.1743\linewidth}%
        \makebox[0pt][c]{\parbox[t]{0.17\linewidth}{\centering NVS\\Only}}%
        \hspace*{0.1705\linewidth}%
        \makebox[0pt][c]{\parbox[t]{0.17\linewidth}{\centering Unified Model}}%
        \hspace*{0.1695\linewidth}%
        \makebox[0pt][c]{\parbox[t]{0.17\linewidth}{\centering Unified Model\\+ MVImgNet* (1/2)}}%
        \hspace*{0.1729\linewidth}%
        \makebox[0pt][c]{\parbox[t]{0.17\linewidth}{\centering Unified Model\\+ MVImgNet*}}%
    }\par}
    \end{minipage}
    \caption{\textbf{Unification Improves Novel-view Synthesis}. Compared with the NVS-only baseline, the unified model can further improve the view synthesis quality.}
    \label{fig:abla_nvs}
    \vspace{-1.5em}
    \end{figure*}

\subsection{Training Objective}
\label{sec_loss}
Uni3D is trained with both labeled multi-view reconstruction data and unlabeled video data. For labeled reconstruction datasets, we use geometric supervision for the reconstruction branch and image reconstruction supervision for the synthesis branch.

\noindent\textbf{Reconstruction Loss. }When 3D and camera annotations are available for a reference view, we supervise the point and camera heads with the corresponding local point map loss and camera loss:
\begin{equation}
\mathcal{L}_\text{rec} = \mathcal{L}_\text{point} + \lambda_\text{cam} \cdot \mathcal{L}_\text{cam},
\end{equation}
where $\mathcal{L}_\text{point}$ and $\mathcal{L}_\text{cam}$ are summed over reference views with annotated point maps and cameras, and the final $\mathcal{L}_\text{rec}$ is a weighted summation of the two losses.

\noindent\textbf{View Synthesis Loss. }For the novel-view synthesis task, we apply photometric novel view rendering losses:
\begin{equation}
    \mathcal{L}_\text{nvs} = \text{MSE} (\hat{I}_j, I_j) + \lambda_\text{perc} \cdot \mathcal{L}_\text{perc}(\hat{I}_j, I_j),
\end{equation}
where $\mathcal{L}_\text{perc}$ is a VGG-based perceptual loss~\cite{johnson2016perceptual}. The rendering loss requires only image pixels and is therefore applicable in both data regimes: labeled multi-view datasets and unlabeled videos.

For a labeled multi-view sample, the full objective is:
\begin{equation}
\mathcal{L}_{\mathrm{labeled}}
=
\mathcal{L}_{\mathrm{point}}
+
\lambda_{\mathrm{cam}}\mathcal{L}_{\mathrm{cam}}
+
\lambda_{\mathrm{nvs}}\mathcal{L}_{\mathrm{nvs}}.
\end{equation}

For an unlabeled video sample, no point maps or camera annotations are used. The model is trained only through target-view synthesis:
\begin{equation}
\mathcal{L}_{\mathrm{unlabeled}}
=
\lambda_{\mathrm{nvs}}\mathcal{L}_{\mathrm{nvs}}.
\end{equation}

The overall objective combines both data sources:
\begin{equation}
\mathcal{L}
=
\mathbb{E}_{\mathcal{D}_{\mathrm{labeled}}}
\left[
\mathcal{L}_{\mathrm{labeled}}
\right]
+
\mathbb{E}_{\mathcal{D}_{\mathrm{unlabeled}}}
\left[
\mathcal{L}_{\mathrm{unlabeled}}
\right].
\end{equation}
This objective allows \ours ~to use different forms of supervision depending on what is available. Labeled multi-view datasets provide explicit geometric supervision for learning accurate point maps and cameras. Unlabeled videos provide dense image-level supervision through target-view synthesis. Because the synthesis decoder is conditioned on cameras predicted by the reconstruction backbone, camera-free videos can still improve the shared visual geometry representation.

\section{Experiments}

In this section, we evaluate our \ours ~in two different settings. First, in  Section~\ref{sec: exp1}, with controlled experiments, we demonstrate that the unified training paradigm benefits both reconstruction and view synthesis tasks, and further show that the performance scales consistently with the amount of unlabeled data within our unified framework. In Section~\ref{sec:exp2}, we then demonstrate how \ours{} can be initialized from large-scale pre-trained reconstruction and view synthesis models and further improve these via unlabeled training.

\begin{figure*}[t]
    \centering
    \includegraphics[width=\linewidth,clip]{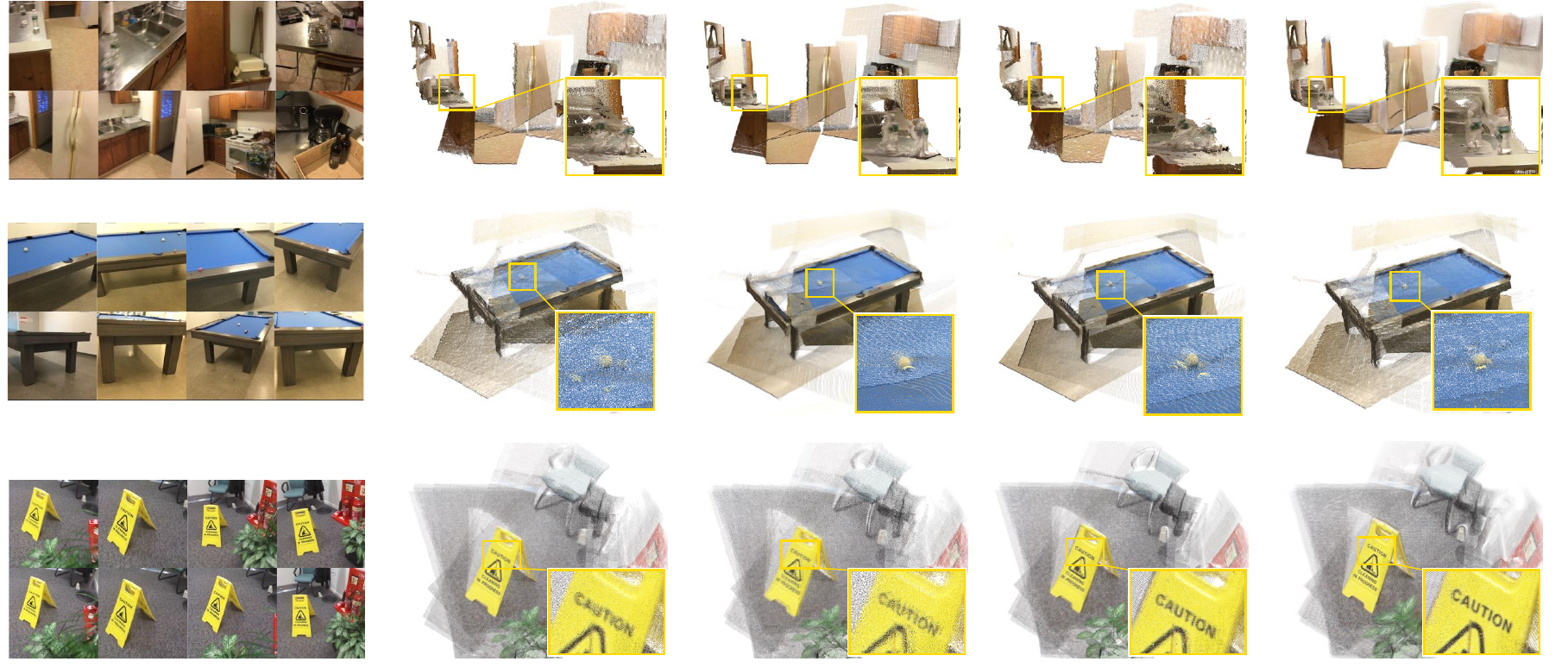}\par
    \vspace{2pt}
    {\small %
    \makebox[\linewidth][l]{%
        \hspace*{0.119\linewidth}%
        \makebox[0pt][c]{Input Images}%
        \hspace*{0.224\linewidth}%
        \makebox[0pt][c]{$\pi^3$}%
        \hspace*{0.189\linewidth}%
        \makebox[0pt][c]{DA3}%
        \hspace*{0.183\linewidth}%
        \makebox[0pt][c]{VGGT-$\Omega$}%
        \hspace*{0.186\linewidth}%
        \makebox[0pt][c]{Ours (Uni3D)}%
    }\par}
    \caption{Qualitative comparisons of $\pi^3$, Depth Anything 3 (DA3), VGGT-$\Omega$ and our Uni3D. Yellow boxes and lower-right zoomed insets highlight water bottles, a billiard ball, and sign lettering (top to bottom). Uni3D preserves these fine structures more clearly, with fewer floating points and less geometric distortion.}
    \label{fig:comp_sota_recon}
    \vspace{-1em}
    \end{figure*}
\begin{table}[t]
\centering
\caption{Comparison of model variants on reconstruction and novel-view synthesis. All settings use CO3Dv2 (1/4); the MVImgNet* row specifies the additional unlabeled data (none, half, or full). `*' denotes data used without 3D or camera annotations.}
\small
\setlength{\tabcolsep}{3pt}
\renewcommand{\arraystretch}{1.15}
\begin{tabular*}{\columnwidth}{@{\extracolsep{\fill}}lccccc}
\toprule
\textbf{Model}
& \shortstack{\textbf{Recon.}\\\textbf{only}}
& \shortstack{\textbf{NVS}\\\textbf{only}}
& \multicolumn{3}{c}{\textbf{Unified Model}} \\
\cmidrule(lr){4-6}
\textbf{MVImgNet*} & -- & -- & -- & 1/2 & Full \\
\midrule
\multicolumn{6}{l}{\textit{Multi-view reconstruction}} \\
RRA@30$\uparrow$ & 0.825 & -- & 0.831 & 0.853 & \first 0.875 \\
RTA@30$\uparrow$ & 0.787 & -- & 0.805 & 0.836 & \first 0.865 \\
MSE$\downarrow$ & 0.412 & -- & 0.410 & 0.408 & \first 0.399 \\
\midrule
\multicolumn{6}{l}{\textit{Novel-view synthesis}} \\
PSNR$\uparrow$ & -- & 19.03 & 19.56 & 20.22 & \first 20.71 \\
SSIM$\uparrow$ & -- & 0.550 & 0.562 & 0.585 & \first 0.590 \\
LPIPS$\downarrow$ & -- & 0.329 & 0.319 & 0.301 & \first 0.283 \\
\bottomrule
\end{tabular*}
\label{tab:baseline}
\vspace{-1em}
\end{table}

\subsection{Unified training and Unlabeled data scaling}
\label{sec: exp1}
We first evaluate whether the unified paradigm improves both visual geometry learning and novel-view synthesis in a controlled setting. We compare against reconstruction and view synthesis baselines using the same training data. We further analyze the scaling behavior by using the unlabeled data. All the models are trained from scratch, except the pre-trained DINOv2 encoder.
\subsubsection{Experimental Setup}
\noindent\textbf{Datasets. }We isolate the effect of unified training in a controlled setting where the data is held fixed across model variants. The labeled portion is a 1/4 split of CO3Dv2~\cite{reizenstein2021common}. The unlabeled portion is MVImgNet~\cite{yu2023mvimgnet}, a dataset of casual object-centric videos that have no annotations. Evaluation is on a held-out CO3Dv2 test split.%

\noindent\textbf{Baselines. }We compare three model variants trained from the same backbone with matched optimizer, batch size, and total training steps, differing only in their training objective and data:
\begin{itemize}
    \item Reconstructor-Only: trained on 1/4 labeled CO3Dv2 with reconstruction losses only.
    \item NVS-Only: trained on 1/4 labeled CO3Dv2 with ground-truth cameras, using only the rendering loss.
    \item Unified Model: the full \ours{} architecture trained jointly with reconstruction and synthesis losses (treats MVImgNet as unlabeled videos without 3D or camera annotations);
\end{itemize}

\vspace{0.5mm}
\noindent\textbf{Metrics. } For the reconstruction tasks, we evaluate both camera pose and geometry predictions. Relative Rotation Accuracy (RRA) and Relative Translation Accuracy (RTA) are used to measure the accuracy of predicted camera rotations and translations. And we use Mean-Square Error (MSE) to assess the geometric correctness of the reconstructed 3D structure. For the novel-view synthesis task, we evaluate with PSNR, SSIM~\cite{wang2004image}, and LPIPS~\cite{zhang2018unreasonable}.

\vspace{0.5mm}

\noindent\textbf{View sampling. }During training, we sample 6--24 frames per
scene at $224\times224$ resolution, shuffle them, and reserve 4 as targets
for novel-view synthesis; the remaining frames serve as references.
For reconstruction evaluation, we use 8 input views.
For novel-view synthesis evaluation, we use 8 reference views and 4
held-out target views per scene. %

\vspace{0.5mm}
\noindent\textbf{Implementation Details. }For the controlled experiments in this subsection, we use a reduced-capacity model: the shared backbone is a DINOv2-Base~\cite{oquab2023dinov2} initialized from the public checkpoint, and the LVSM-style synthesis decoder uses a smaller stack of transformer blocks than the original LVSM~\cite{jin2024lvsm}, which is then trained from scratch.

\subsubsection{Unification Improves Reconstruction \& NVS}

As shown in Table~\ref{tab:baseline}, the reconstruction-only baseline achieves strong performance when trained on the labeled CO3Dv2 subset, but its geometry learning is limited by the amount of available 3D supervision. The unified model improves over this baseline on all reconstruction metrics. Qualitative results are shown in Figure~\ref{fig:abla_recon}. This shows that the novel-view synthesis objective provides additional supervision for the shared backbone. Although the synthesis loss is applied only at the image level, synthesizing target views requires the model to infer view-consistent scene structure and camera information. As a result, the synthesis branch acts as a dense supervisory signal that improves the geometry representation used by the reconstruction branch.

We also compare the unified model with an NVS-only baseline trained on the same CO3Dv2 subset, where the NVS-only baseline uses the ground-truth cameras. As shown in Table~\ref{tab:baseline}, the unified model achieves better metrics, showing that reconstruction supervision benefits view synthesis. Qualitative comparisons are provided in Figure~\ref{fig:abla_nvs}. In the NVS-only model, target-view prediction is learned only from image reconstruction losses. In contrast, the unified model is additionally supervised to predict explicit geometry and cameras. This encourages the shared representation to encode camera-aware and geometry-aware information, which provides a stronger scene representation for the synthesis decoder. These results indicate that reconstruction and view synthesis are complementary: view synthesis improves the geometry backbone, while reconstruction improves the quality and consistency of target-view synthesis.

\subsubsection{Adding Unlabeled Data Further Improves Both}
 We further test whether Uni3D can benefit from videos without 3D or camera annotations. Besides the CO3Dv2 subset, we now add MVImgNet as the unlabeled data for our unified model.
As shown in Table~\ref{tab:baseline}, adding half of MVImgNet improves both reconstruction and view synthesis. And scaling to the full MVImgNet dataset further improves performance. These results demonstrate that unlabeled videos provide useful supervision for the shared visual geometry representation, and that Uni3D can scale geometry learning beyond datasets with explicit 3D annotations.

\begin{table*}[t]
\centering
\caption{Comparison on Reconstruction across CO3Dv2, 7-scenes, NRGBD, and ScanNet benchmarks. Best and second-best results are highlighted in yellow and light yellow, respectively.}
\setlength{\tabcolsep}{1pt}
\renewcommand{\arraystretch}{1.05}
\resizebox{\textwidth}{!}{
\begin{tabular}{lcccccccccccc}
\toprule
\textbf{Methods}
& \multicolumn{3}{c}{\textbf{CO3Dv2}}
& \multicolumn{3}{c}{\textbf{7-scenes}}
& \multicolumn{3}{c}{\textbf{NRGBD}}
& \multicolumn{3}{c}{\textbf{ScanNet}} \\
\cmidrule(lr){2-4}
\cmidrule(lr){5-7}
\cmidrule(lr){8-10}
\cmidrule(lr){11-13}
& \textbf{AUC@30$\uparrow$}
& \textbf{MSE$\downarrow$}
& $\boldsymbol{\delta<1.25\uparrow}$
& \textbf{AUC@30$\uparrow$}
& \textbf{MSE$\downarrow$}
& $\boldsymbol{\delta<1.25\uparrow}$
& \textbf{AUC@30$\uparrow$}
& \textbf{MSE$\downarrow$}
& $\boldsymbol{\delta<1.25\uparrow}$
& \textbf{AUC@30$\uparrow$}
& \textbf{MSE$\downarrow$}
& $\boldsymbol{\delta<1.25\uparrow}$ \\
\midrule

$\pi^3$
& 90.07 & \second 0.165 & \second 0.969
& 75.34 & 0.175 & \second 0.935
& 95.30 & \second 0.040 & 0.990
& \second 66.54 & \second 0.140 & \second 0.987 \\

Depth Anything 3
& 89.08 & 0.256 & 0.932
& \second 77.10 & \second 0.174 & 0.927
& \second 96.60 & 0.042 & \first 0.994
& 64.21 & 0.186 & 0.981 \\

VGGT-$\Omega$
& \second 90.44 & 0.174 & 0.953
& 75.63 & 0.182 & 0.931
& \first 97.86 & \first 0.039 & 0.990
& 65.65 & 0.158 & 0.985\\

Uni3D
& \first 90.85 & \first 0.146 & \first 0.975
& \first 77.82 & \first 0.164 & \first 0.937
& 95.85 & \first 0.039 & \second 0.991
& \first 70.03 & \first 0.112 & \first 0.990 \\
\bottomrule
\end{tabular}
}
\vspace{-0.8em}
\label{tab:recon_sota}
\end{table*}

\begin{table}[t]
\centering
\caption{Comparison on Novel-view Synthesis across CO3Dv2 and ScanNet benchmarks.}
\footnotesize
\setlength{\tabcolsep}{2pt}
\renewcommand{\arraystretch}{1.08}
\begin{tabular*}{\columnwidth}{@{\extracolsep{\fill}}lcccccc@{}}
\toprule
\textbf{Methods}
& \multicolumn{3}{c}{\textbf{CO3Dv2}}
& \multicolumn{3}{c}{\textbf{ScanNet}} \\
\cmidrule(lr){2-4}
\cmidrule(lr){5-7}
& \textbf{PSNR$\uparrow$}
& \textbf{SSIM$\uparrow$}
& \textbf{LPIPS$\downarrow$}
& \textbf{PSNR$\uparrow$}
& \textbf{SSIM$\uparrow$}
& \textbf{LPIPS$\downarrow$} \\
\midrule
LVSM
& 19.69 & 0.587 & 0.367
& 15.58 & 0.574 & 0.591 \\

RayZer
& 20.21  & 0.579 & 0.386
& 17.41 & 0.614 & 0.620 \\

Uni3D
& \first 23.88 & \first 0.737 & \first 0.243
& \first 18.71 & \first 0.739 & \first 0.466 \\
\bottomrule
\end{tabular*}
\vspace{-1em}
\label{tab:nvs_sota}
\end{table}

\subsection{Unifying and Improving Large-scale Models}
\label{sec:exp2}
We next use Uni3D to unify recent popular multi-view reconstruction and view synthesis methods and further improve them with unlabeled data training. In particular, we initialize our DINOv2 backbone from the pre-trained Depth Anything 3 `DA3-Giant' variant and initialize the Transformer blocks within the synthesis branch from LVSM pretrained weights. Then we use a lightweight adapter to project DINOv2's per-patch features into LVSM's token space.
\subsubsection{Experimental Setup}
\noindent\textbf{Datasets. }We finetune our method on a mixture of labeled 3D datasets and unlabeled video datasets. Our labeled datasets include CO3Dv2~\cite{reizenstein2021common}, Habitat~\cite{savva2019habitat}, ScanNet~\cite{dai2017scannet}, ScanNet++~\cite{yeshwanth2023scannet++}, MegaDepth~\cite{li2018megadepth}, BlendedMVS~\cite{yao2020blendedmvs}, and StaticThings3D~\cite{schroppel2022benchmark}, which provide ground-truth camera poses and geometry for supervised learning. For unlabeled video training, we use MVImgNet~\cite{yu2023mvimgnet}, RealEstate10K~\cite{zhou2018stereo}, DL3DV~\cite{ling2024dl3dv}, SpatialVID~\cite{wang2025spatialvid}, and EPIC-KITCHENS~\cite{damen2018scaling}, without using 3D or camera annotations for supervision.
For evaluation on the reconstruction task, we use test datasets including CO3Dv2~\cite{reizenstein2021common}, ScanNet~\cite{dai2017scannet}, NRGBD~\cite{azinovic2022neural}, and 7-Scenes~\cite{shotton2013scene}. For evaluation on the novel-view synthesis task, we use test datasets including CO3Dv2~\cite{reizenstein2021common} and ScanNet~\cite{dai2017scannet}.

\vspace{0.5mm}
\noindent\textbf{Baselines. }We compare \ours ~with feed-forward visual geometry learning baselines: $\pi^3$~\cite{wang2025pi}, Depth Anything 3~\cite{lin2025depth}, and VGGT-$\Omega$~\cite{wang2026vggtomega}. We also compare \ours ~with recent novel-view synthesis methods including LVSM~\cite{jin2024lvsm} and RayZer~\cite{jiang2025rayzer}. Note that both LVSM and RayZer are trained on a single dataset. For a fair comparison, we fine-tune these methods on the same labeled datasets we use.

\vspace{0.5mm}
\noindent\textbf{Metrics. }We use AUC@30 for camera pose evaluation and MSE for 3D geometry. For depth estimation, we report threshold accuracy ($\delta<1.25$), the fraction of valid pixels whose predicted-to-ground-truth depth ratio and its reciprocal are both below 1.25. We use PSNR, SSIM, and LPIPS for novel-view synthesis.

\vspace{0.5mm}
\noindent\textbf{View sampling. }During fine-tuning, we shuffle each scene's
sampled frames and reserve four targets for novel-view synthesis.
We evaluate reconstruction with eight input views and novel-view synthesis
with eight reference views and four held-out target views,
all at $504\times504$ resolution.
All methods use the same sampled views, view counts, and resolution within each dataset.

\vspace{0.5mm}
\noindent\textbf{Implementation Details.} At the early training stage, we freeze the multi-view encoder and synthesis decoder, and only train the adapter and reconstructor heads. Then we jointly fine-tune the whole model.

\subsubsection{Comparison with Reconstruction \& NVS Methods}
Table~\ref{tab:recon_sota} reports the quantitative reconstruction results, and Figure~\ref{fig:comp_sota_recon} shows qualitative comparisons.
Uni3D achieves competitive performance across camera and geometry metrics. Compared
with reconstruction-only methods, Uni3D benefits from the additional view-synthesis objective,
which provides dense image-level supervision and encourages the shared backbone to learn view-
consistent geometry. These results show that adding a synthesis branch does not compromise explicit
reconstruction performance; instead, unified training improves the visual geometry learning.

In Table~\ref{tab:nvs_sota}, \ours ~outperforms both LVSM and RayZer across all metrics on CO3Dv2 and ScanNet. These gains show that explicit geometry learning provides a stronger scene representation for novel-view synthesis. Unlike LVSM, which relies on externally provided camera conditioning, and RayZer, which learns primarily from rendering losses, Uni3D uses predicted cameras and geometry tokens from the reconstruction backbone to condition target-view synthesis. This unified design enables the synthesis branch to benefit from geometric supervision while still supporting camera-free training on unlabeled videos. %

\section{Discussion}
We presented \ours{}, a unified model for multi-view reconstruction and novel-view synthesis that aims to scale visual geometry learning beyond annotated 3D datasets. Uni3D uses a shared multi-view backbone to produce geometry and camera representations, which are decoded for explicit reconstruction and used to condition novel-view synthesis. By introducing asymmetric attention and learned camera-conditioned view synthesis, Uni3D can train jointly on labeled multi-view data and unlabeled videos without requiring camera annotations. Experiments show that unified training improves both reconstruction and novel-view synthesis, and that adding unlabeled videos further improves performance. For future directions, since our synthesis branch can be any novel-view synthesis method, diffusion-based methods can be leveraged to yield better visual results compared with regression-based ones. Moreover, our target tasks remain static-scene reconstruction and novel-view synthesis, even when training on videos with dynamic content. In the future, we can further scale visual geometry learning in a 4D setting, with more unlabeled data available.

\iftoggle{showllmusage}{%
\section*{LLM Usage Statement}
We used OpenAI tools (ChatGPT and Codex) for assistance with manuscript polishing and code refinement.
The authors take responsibility for all scientific claims, results, citations, and the final content of the paper.
}{}

\iftoggle{sharedbibliography}{}{%
{\small
\bibliographystyle{ieeenat_fullname}
\bibliography{main}
}
}

\section*{Acknowledgement}
This work was supported in part by NSF Award IIS-2345610.
This work used Bridges-2 at Pittsburgh Supercomputing Center through allocation CIS260235 from the ACCESS program, which is supported by National Science Foundation grants \#2138259, \#2138286, \#2138307, \#2137603, and \#2138296.

{\small
\bibliographystyle{ieeenat_fullname}
\bibliography{main}

@inproceedings{wang2025vggt,
  title={Vggt: Visual geometry grounded transformer},
  author={Wang, Jianyuan and Chen, Minghao and Karaev, Nikita and Vedaldi, Andrea and Rupprecht, Christian and Novotny, David},
  booktitle={CVPR},
  year={2025}
}

@inproceedings{wang2026vggtomega,
  title={{VGGT-$\Omega$}},
  author={Wang, Jianyuan and Chen, Minghao and Zhang, Shangzhan and Karaev, Nikita and Sch{\"o}nberger, Johannes and Labatut, Patrick and Bojanowski, Piotr and Novotny, David and Vedaldi, Andrea and Rupprecht, Christian},
  booktitle={CVPR},
  year={2026}
}

@article{wang2025pi,
  title={$\pi^3$: Permutation-Equivariant Visual Geometry Learning},
  author={Wang, Yifan and Zhou, Jianjun and Zhu, Haoyi and Chang, Wenzheng and Zhou, Yang and Li, Zizun and Chen, Junyi and Pang, Jiangmiao and Shen, Chunhua and He, Tong},
  journal={ICLR},
  year={2026}
}

@article{lin2025depth,
  title={Depth anything 3: Recovering the visual space from any views},
  author={Lin, Haotong and Chen, Sili and Liew, Junhao and Chen, Donny Y and Li, Zhenyu and Shi, Guang and Feng, Jiashi and Kang, Bingyi},
  journal={ICLR},
  year={2026}
}

@article{jin2024lvsm,
  title={Lvsm: A large view synthesis model with minimal 3d inductive bias},
  author={Jin, Haian and Jiang, Hanwen and Tan, Hao and Zhang, Kai and Bi, Sai and Zhang, Tianyuan and Luan, Fujun and Snavely, Noah and Xu, Zexiang},
  journal={ICLR},
  year={2025}
}

@inproceedings{zhou2025stable,
  title={Stable virtual camera: Generative view synthesis with diffusion models},
  author={Zhou, Jensen and Gao, Hang and Voleti, Vikram and Vasishta, Aaryaman and Yao, Chun-Han and Boss, Mark and Torr, Philip and Rupprecht, Christian and Jampani, Varun},
  booktitle={ICCV},
  year={2025}
}

@article{hong2023lrm,
  title={Lrm: Large reconstruction model for single image to 3d},
  author={Hong, Yicong and Zhang, Kai and Gu, Jiuxiang and Bi, Sai and Zhou, Yang and Liu, Difan and Liu, Feng and Sunkavalli, Kalyan and Bui, Trung and Tan, Hao},
  journal={ICLR},
  year={2024}
}

@inproceedings{zhang2024gs,
  title={Gs-lrm: Large reconstruction model for 3d gaussian splatting},
  author={Zhang, Kai and Bi, Sai and Tan, Hao and Xiangli, Yuanbo and Zhao, Nanxuan and Sunkavalli, Kalyan and Xu, Zexiang},
  booktitle={ECCV},
  year={2024},
}

@inproceedings{chen2024mvsplat,
  title={Mvsplat: Efficient 3d gaussian splatting from sparse multi-view images},
  author={Chen, Yuedong and Xu, Haofei and Zheng, Chuanxia and Zhuang, Bohan and Pollefeys, Marc and Geiger, Andreas and Cham, Tat-Jen and Cai, Jianfei},
  booktitle={ECCV},
  year={2024},
}

@inproceedings{jiang2025rayzer,
  title={Rayzer: A self-supervised large view synthesis model},
  author={Jiang, Hanwen and Tan, Hao and Wang, Peng and Jin, Haian and Zhao, Yue and Bi, Sai and Zhang, Kai and Luan, Fujun and Sunkavalli, Kalyan and Huang, Qixing and others},
  booktitle={ICCV},
  year={2025}
}

@article{prestel2026rayder,
  title={{RayDer}: Scalable Self-Supervised Novel View Synthesis from Real-World Video},
  author={Prestel, Ulrich and Baumann, Stefan Andreas and Stracke, Nick and Ommer, Bj{\"o}rn},
  journal={arXiv preprint arXiv:2605.31535},
  year={2026}
}

@book{hartley2003multiple,
  title={Multiple view geometry in computer vision},
  author={Hartley, Richard and Zisserman, Andrew},
  year={2003},
  publisher={Cambridge university press}
}

@article{ozyecsil2017survey,
  title={A survey of structure from motion*.},
  author={{\"O}zye{\c{s}}il, Onur and Voroninski, Vladislav and Basri, Ronen and Singer, Amit},
  journal={Acta Numerica},
  volume={26},
  pages={305--364},
  year={2017},
  publisher={Cambridge University Press}
}

@inproceedings{schonberger2016structure,
  title={Structure-from-motion revisited},
  author={Schonberger, Johannes L and Frahm, Jan-Michael},
  booktitle={CVPR},
  year={2016}
}

@article{furukawa2015multi,
  title={Multi-view stereo: A tutorial},
  author={Furukawa, Yasutaka and Hern{\'a}ndez, Carlos},
  journal={Foundations and Trends in Computer Graphics and Vision},
  volume={9},
  number={1-2},
  pages={1--148},
  year={2015},
  publisher={Emerald Publishing Limited}
}

@inproceedings{schonberger2016pixelwise,
  title={Pixelwise view selection for unstructured multi-view stereo},
  author={Sch{\"o}nberger, Johannes L and Zheng, Enliang and Frahm, Jan-Michael and Pollefeys, Marc},
  booktitle={ECCV},
  year={2016},
}

@article{yariv2020multiview,
  title={Multiview neural surface reconstruction by disentangling geometry and appearance},
  author={Yariv, Lior and Kasten, Yoni and Moran, Dror and Galun, Meirav and Atzmon, Matan and Ronen, Basri and Lipman, Yaron},
  journal={NeurIPS},
  year={2020}
}

@inproceedings{wang2024dust3r,
  title={Dust3r: Geometric 3d vision made easy},
  author={Wang, Shuzhe and Leroy, Vincent and Cabon, Yohann and Chidlovskii, Boris and Revaud, Jerome},
  booktitle={CVPR},
  year={2024}
}

@inproceedings{leroy2024grounding,
  title={Grounding image matching in 3d with mast3r},
  author={Leroy, Vincent and Cabon, Yohann and Revaud, J{\'e}r{\^o}me},
  booktitle={ECCV},
  year={2024},
}

@inproceedings{yu2021pixelnerf,
  title={pixelnerf: Neural radiance fields from one or few images},
  author={Yu, Alex and Ye, Vickie and Tancik, Matthew and Kanazawa, Angjoo},
  booktitle={CVPR},
  year={2021}
}

@inproceedings{wang2021ibrnet,
  title={Ibrnet: Learning multi-view image-based rendering},
  author={Wang, Qianqian and Wang, Zhicheng and Genova, Kyle and Srinivasan, Pratul P and Zhou, Howard and Barron, Jonathan T and Martin-Brualla, Ricardo and Snavely, Noah and Funkhouser, Thomas},
  booktitle={CVPR},
  year={2021}
}

@inproceedings{sajjadi2022scene,
  title={Scene representation transformer: Geometry-free novel view synthesis through set-latent scene representations},
  author={Sajjadi, Mehdi SM and Meyer, Henning and Pot, Etienne and Bergmann, Urs and Greff, Klaus and Radwan, Noha and Vora, Suhani and Lu{\v{c}}i{\'c}, Mario and Duckworth, Daniel and Dosovitskiy, Alexey and others},
  booktitle={CVPR},
  year={2022}
}

@inproceedings{charatan2024pixelsplat,
  title={pixelsplat: 3d gaussian splats from image pairs for scalable generalizable 3d reconstruction},
  author={Charatan, David and Li, Sizhe Lester and Tagliasacchi, Andrea and Sitzmann, Vincent},
  booktitle={CVPR},
  year={2024}
}

@inproceedings{tian2023mononerf,
  title={Mononerf: Learning a generalizable dynamic radiance field from monocular videos},
  author={Tian, Fengrui and Du, Shaoyi and Duan, Yueqi},
  booktitle={ICCV},
  year={2023}
}

@inproceedings{sajjadi2023rust,
  title={Rust: Latent neural scene representations from unposed imagery},
  author={Sajjadi, Mehdi SM and Mahendran, Aravindh and Kipf, Thomas and Pot, Etienne and Duckworth, Daniel and Lu{\v{c}}i{\'c}, Mario and Greff, Klaus},
  booktitle={CVPR},
  year={2023}
}

@article{chen2026wildrayzer,
  title={WildRayZer: Self-supervised Large View Synthesis in Dynamic Environments},
  author={Chen, Xuweiyi and Zhou, Wentao and Cheng, Zezhou},
  journal={CVPR},
  year={2026}
}

@article{zhao2025rayzer,
  title={E-rayzer: Self-supervised 3d reconstruction as spatial visual pre-training},
  author={Zhao, Qitao and Tan, Hao and Wang, Qianqian and Bi, Sai and Zhang, Kai and Sunkavalli, Kalyan and Tulsiani, Shubham and Jiang, Hanwen},
  journal={CVPR},
  year={2026}
}

@inproceedings{reizenstein2021common,
  title={Common objects in 3d: Large-scale learning and evaluation of real-life 3d category reconstruction},
  author={Reizenstein, Jeremy and Shapovalov, Roman and Henzler, Philipp and Sbordone, Luca and Labatut, Patrick and Novotny, David},
  booktitle={ICCV},
  year={2021}
}

@inproceedings{yu2023mvimgnet,
  title={Mvimgnet: A large-scale dataset of multi-view images},
  author={Yu, Xianggang and Xu, Mutian and Zhang, Yidan and Liu, Haolin and Ye, Chongjie and Wu, Yushuang and Yan, Zizheng and Zhu, Chenming and Xiong, Zhangyang and Liang, Tianyou and others},
  booktitle={CVPR},
  year={2023}
}

@article{wang2025spatialvid,
  title={{SpatialVID}: A Large-Scale Video Dataset with Spatial Annotations},
  author={Wang, Jiahao and Yuan, Yufeng and Zheng, Rujie and Lin, Youtian and Gao, Jian and Chen, Lin-Zhuo and Bao, Yajie and Zhang, Yi and Zeng, Chang and Zhou, Yanxi and others},
  journal={arXiv preprint arXiv:2509.09676},
  year={2025}
}

@inproceedings{damen2018scaling,
  title={Scaling Egocentric Vision: The {EPIC-KITCHENS} Dataset},
  author={Damen, Dima and Doughty, Hazel and Farinella, Giovanni Maria and Fidler, Sanja and Furnari, Antonino and Kazakos, Evangelos and Moltisanti, Davide and Munro, Jonathan and Perrett, Toby and Price, Will and Wray, Michael},
  booktitle={ECCV},
  year={2018}
}

@article{wang2004image,
  title={Image quality assessment: from error visibility to structural similarity},
  author={Wang, Zhou and Bovik, Alan C and Sheikh, Hamid R and Simoncelli, Eero P},
  journal={TIP},
  year={2004},
  publisher={IEEE}
}

@inproceedings{zhang2018unreasonable,
  title={The unreasonable effectiveness of deep features as a perceptual metric},
  author={Zhang, Richard and Isola, Phillip and Efros, Alexei A and Shechtman, Eli and Wang, Oliver},
  booktitle={CVPR},
  year={2018}
}

@article{oquab2023dinov2,
  title={Dinov2: Learning robust visual features without supervision},
  author={Oquab, Maxime and Darcet, Timoth{\'e}e and Moutakanni, Th{\'e}o and Vo, Huy and Szafraniec, Marc and Khalidov, Vasil and Fernandez, Pierre and Haziza, Daniel and Massa, Francisco and El-Nouby, Alaaeldin and others},
  journal={arXiv preprint arXiv:2304.07193},
  year={2023}
}

@inproceedings{savva2019habitat,
  title={Habitat: A platform for embodied ai research},
  author={Savva, Manolis and Kadian, Abhishek and Maksymets, Oleksandr and Zhao, Yili and Wijmans, Erik and Jain, Bhavana and Straub, Julian and Liu, Jia and Koltun, Vladlen and Malik, Jitendra and others},
  booktitle={ICCV},
  pages={9339--9347},
  year={2019}
}

@inproceedings{dai2017scannet,
  title={Scannet: Richly-annotated 3d reconstructions of indoor scenes},
  author={Dai, Angela and Chang, Angel X and Savva, Manolis and Halber, Maciej and Funkhouser, Thomas and Nie{\ss}ner, Matthias},
  booktitle={CVPR},
  year={2017}
}

@inproceedings{yeshwanth2023scannet++,
  title={Scannet++: A high-fidelity dataset of 3d indoor scenes},
  author={Yeshwanth, Chandan and Liu, Yueh-Cheng and Nie{\ss}ner, Matthias and Dai, Angela},
  booktitle={ICCV},
  year={2023}
}

@inproceedings{li2018megadepth,
  title={Megadepth: Learning single-view depth prediction from internet photos},
  author={Li, Zhengqi and Snavely, Noah},
  booktitle={CVPR},
  year={2018}
}

@inproceedings{yao2020blendedmvs,
  title={Blendedmvs: A large-scale dataset for generalized multi-view stereo networks},
  author={Yao, Yao and Luo, Zixin and Li, Shiwei and Zhang, Jingyang and Ren, Yufan and Zhou, Lei and Fang, Tian and Quan, Long},
  booktitle={CVPR},
  year={2020}
}

@inproceedings{schroppel2022benchmark,
  title={A benchmark and a baseline for robust multi-view depth estimation},
  author={Schr{\"o}ppel, Philipp and Bechtold, Jan and Amiranashvili, Artemij and Brox, Thomas},
  booktitle={3DV},
  year={2022},
}

@article{zhou2018stereo,
  title={Stereo magnification: Learning view synthesis using multiplane images},
  author={Zhou, Tinghui and Tucker, Richard and Flynn, John and Fyffe, Graham and Snavely, Noah},
  journal={SIGGRAPH},
  year={2018}
}

@inproceedings{ling2024dl3dv,
  title={Dl3dv-10k: A large-scale scene dataset for deep learning-based 3d vision},
  author={Ling, Lu and Sheng, Yichen and Tu, Zhi and Zhao, Wentian and Xin, Cheng and Wan, Kun and Yu, Lantao and Guo, Qianyu and Yu, Zixun and Lu, Yawen and others},
  booktitle={CVPR},
  year={2024}
}

@inproceedings{azinovic2022neural,
  title={Neural rgb-d surface reconstruction},
  author={Azinovi{\'c}, Dejan and Martin-Brualla, Ricardo and Goldman, Dan B and Nie{\ss}ner, Matthias and Thies, Justus},
  booktitle={CVPR},
  year={2022}
}

@inproceedings{shotton2013scene,
  title={Scene coordinate regression forests for camera relocalization in RGB-D images},
  author={Shotton, Jamie and Glocker, Ben and Zach, Christopher and Izadi, Shahram and Criminisi, Antonio and Fitzgibbon, Andrew},
  booktitle={CVPR},
  year={2013}
}

@inproceedings{johnson2016perceptual,
  title={Perceptual losses for real-time style transfer and super-resolution},
  author={Johnson, Justin and Alahi, Alexandre and Fei-Fei, Li},
  booktitle={ECCV},
  year={2016},
}

@inproceedings{wang2025moge,
  title={Moge: Unlocking accurate monocular geometry estimation for open-domain images with optimal training supervision},
  author={Wang, Ruicheng and Xu, Sicheng and Dai, Cassie and Xiang, Jianfeng and Deng, Yu and Tong, Xin and Yang, Jiaolong},
  booktitle={CVPR},
  year={2025}
}

@inproceedings{barron2022mipnerf360,
  title={{Mip-NeRF 360}: Unbounded Anti-Aliased Neural Radiance Fields},
  author={Barron, Jonathan T. and Mildenhall, Ben and Verbin, Dor and Srinivasan, Pratul P. and Hedman, Peter},
  booktitle={CVPR},
  year={2022}
}

@article{jiang2025anysplat,
  title={{AnySplat}: Feed-forward {3D Gaussian Splatting} from Unconstrained Views},
  author={Jiang, Lihan and Mao, Yucheng and Xu, Linning and Lu, Tao and Ren, Kerui and Jin, Yichen and Xu, Xudong and Yu, Mulin and Pang, Jiangmiao and Zhao, Feng and Lin, Dahua and Dai, Bo},
  journal={ACM Transactions on Graphics (TOG)},
  volume={44},
  number={6},
  pages={1--16},
  year={2025}
}

@inproceedings{ye2026yonosplat,
  title={{YoNoSplat}: You Only Need One Model for Feedforward {3D Gaussian Splatting}},
  author={Ye, Botao and Chen, Boqi and Xu, Haofei and Barath, Daniel and Pollefeys, Marc},
  booktitle={ICLR},
  year={2026}
}

@inproceedings{xu2025depthsplat,
  title={{DepthSplat}: Connecting Gaussian Splatting and Depth},
  author={Xu, Haofei and Peng, Songyou and Wang, Fangjinhua and Blum, Hermann and Barath, Daniel and Geiger, Andreas and Pollefeys, Marc},
  booktitle={CVPR},
  year={2025}
}

@inproceedings{xiang2026rng,
  title={{RnG}: A Unified Transformer for Complete {3D} Modeling from Partial Observations},
  author={Xiang, Mochu and Shen, Zhelun and Li, Xuesong and Ren, Jiahui and Zhang, Jing and Zhao, Chen and Liu, Shanshan and Feng, Haocheng and Wang, Jingdong and Dai, Yuchao},
  booktitle={CVPR},
  year={2026}
}

@inproceedings{huang2026nas3r,
  title={From None to All: Self-Supervised {3D} Reconstruction via Novel View Synthesis},
  author={Huang, Ranran and Luo, Weixun and Mao, Ye and Mikolajczyk, Krystian},
  booktitle={CVPR},
  year={2026}
}

@inproceedings{li2026iris,
  title={{IRIS}: Implicit Rendering Matters for Pose-Free Novel View Synthesis},
  author={Li, Wenyu and Liu, Sidun and Qiao, Peng and Dou, Yong and Hu, Tongrui},
  booktitle={ACM Multimedia},
  year={2026}
}
}
\clearpage
\maketitlesupplementary
\section{Training Details}
\label{train}

\subsection{Optimization and training budget}
\label{supp:optimization}

\paragraph{Controlled experiments.}
We initialize the encoder from DINOv2-Base and randomly initialize the reconstruction heads, projection layers, and synthesis decoder. All components of the unified model are optimized jointly from the first step, without a data curriculum or branch-freezing schedule. Training uses four A6000 GPUs for 100k steps with a base learning rate of $5\times10^{-5}$. The task-specific baselines use the same training budget and their respective reconstruction-only or synthesis-only objectives.

\paragraph{Fine-tuning pretrained models.}
For the large-scale experiments, we initialize the encoder from DA3-Giant and the synthesis Transformer from LVSM. We connect them with an adapter: a single linear layer without bias that projects each 3072-dimensional reference-view geometry feature from DA3-Giant into a 768-dimensional LVSM input token. The projection weights are shared across all reference views and patch positions; the resulting tokens provide the scene representation to the synthesis Transformer. We first freeze these pretrained components and train the adapter and reconstruction heads for 10k steps with a learning rate of $5\times10^{-5}$ on four A6000 GPUs. We then unfreeze all parameters and jointly fine-tune for 150k steps with a learning rate of $5\times10^{-6}$. This two-stage optimization schedule is specific to the pretrained-model setting.

\paragraph{Dynamic batches and update accounting.}
We distinguish a micro-step, which processes one batch per GPU, from an optimizer update, which accumulates gradients over $G$ micro-steps. Following the dynamic batching strategy of $\pi^3$~\cite{wang2025pi}, a GPU with an image budget $M$ processes $\lfloor M/N\rfloor$ scenes when each scene contains $N$ views. Reference and target images both count toward this budget. View counts are sampled uniformly over the configured integer range; each local batch uses a common view count and image resolution. With $R$ GPUs, the number of images contributing to an update is
\begin{equation}
B_{\mathrm{img}}=\sum_{g=1}^{G}\sum_{r=1}^{R}
N_{g,r}\left\lfloor\frac{M}{N_{g,r}}\right\rfloor
\leq RGM.
\end{equation}
Thus the controlled setting ($R=4$, $G=1$, $M=64$) has a budget of at most 256 images per update; the actual number depends on the sampled view counts.

\subsection{View sampling}
\label{supp:data_sampling}

\paragraph{Reference and target views.}
For both controlled experiments and high-resolution fine-tuning, we sample $N$ frames from each scene or video clip, with $N$ ranging from 6 to 24. We shuffle the sampled frames and reserve four as synthesis targets, using the remaining $N-4$ frames as references.
\paragraph{Supervision by data source.}
A labeled batch receives both reconstruction and synthesis losses, with point-map and camera supervision applied to the reference views. A video batch receives only the synthesis loss on the held-out target frames. Camera annotations supplied by a video dataset are not used for supervision in this setting: target cameras are predicted internally, so the rendering loss backpropagates through the camera prediction and reference-view features into the shared backbone. We combine image-space MSE with VGG perceptual loss at weight~$0.5$.

\subsection{Image preprocessing and augmentation}
\label{supp:preprocessing}

\paragraph{Spatial preprocessing.}
Controlled experiments use images resized and cropped to $224\times224$. For high-resolution training, the resolution sampler draws a nominal image area uniformly from $[100{,}000,255{,}000]$ pixels and an aspect ratio $W/H$ uniformly from $[0.5,2.0]$. Height and width are rounded to multiples of the $14$-pixel patch size. A pool of eight resolutions is regenerated at each epoch, and a common resolution is selected for each local batch. For labeled RGB-D data, cropping and resizing are applied consistently to RGB images and depth maps, with camera intrinsics updated accordingly. The reconstruction loaders additionally use focal crop augmentation with scale in $[0.9,1.0]$ and a random resize margin of 0--15 pixels before the final crop. RGB-only video loaders resize images while preserving aspect ratio and crop them to the selected output size. Evaluation disables stochastic augmentation and uses the resolution specified by the corresponding experimental protocol.

\paragraph{Photometric augmentation.}
The training transform samples brightness, contrast, saturation, and gamma factors independently from $[0.7,1.3]$, and a hue offset from $[-0.1,0.1]$.%

\section{Additional Evaluation}
\label{additional_eval}

\subsection{Evaluation metrics and alignment}
\label{supp:eval_metrics}
We evaluate geometry on input views using ground-truth validity masks and synthesis on held-out targets. Metrics are computed per scene and averaged equally within each dataset.

\paragraph{Camera pose: RRA, RTA, and AUC.}
Following prior work~\cite{wang2025pi,wang2025vggt,wang2026vggtomega}, we evaluate all unordered view pairs, with relative poses $\mathbf{T}_i\mathbf{T}_j^{-1}$ for world-to-camera matrices. RRA@$\tau$ and RTA@$\tau$ measure the fractions of pairs with rotation and translation-direction angular errors below $\tau$ degrees; translation error accounts for sign ambiguity via the absolute inner product. AUC@$\tau$ integrates the joint success rate over thresholds up to $\tau$, normalized by $\tau$ and computed with one-degree bins; a pair succeeds when both errors fall below the threshold. We report RRA and RTA as fractions and AUC@30 as a percentage.

\paragraph{Aligned point-map error.}
For the 3D point-map metric reported as MSE, we fit a single similarity transform over all GT-valid pixels in each scene. Both point sets are then centered and scaled using the GT centroid and mean radius. The score is the mean Euclidean distance between corresponding predicted and ground-truth points.

\paragraph{Depth: Abs Rel and threshold accuracy.}
Depth is the $z$ component of each local point map. We align predicted depth per view by the ratio of GT and predicted medians, using valid pixels with finite predictions and finite positive GT depth. Abs Rel is the mean absolute relative error; $\delta_{1.25}$ is the fraction with predicted-to-GT and GT-to-predicted depth ratios both below $1.25$. For this threshold metric, aligned predictions are clamped below at $10^{-5}$. Views with fewer than 16 valid pixels are skipped; within each scene, view scores are weighted by their valid-pixel counts.

\paragraph{Point clouds: accuracy, completeness, and normal consistency.}
We use the same similarity alignment and GT-scale normalization as above, without ICP. Accuracy and completeness are mean nearest-neighbor distances from prediction to GT and vice versa. NC averages absolute unit-normal dot products at nearest-neighbor correspondences in both directions. Normals use cross products of rightward and downward grid differences, retaining valid pixel triplets with non-degenerate normals. We sample at most 20,000 locations per scene using shared indices for both point sets and seed 0. Accuracy and completeness are dimensionless and lower is better; NC lies in $[0,1]$ and higher is better.

\subsection{Comparison with state-of-the-art methods}
\label{sec:sota_geometry}
We further compare Uni3D with $\pi^3$~\cite{wang2025pi}, Depth Anything 3~\cite{lin2025depth}, and VGGT-$\Omega$~\cite{wang2026vggtomega} using additional depth and point-map metrics. We evaluate the baselines from their official pretrained checkpoints under a shared protocol, using the same input views, view counts, and image resolution for all methods within each dataset.

\paragraph{Depth estimation.}
For depth estimation, we consider CO3Dv2~\cite{reizenstein2021common}, 7-Scenes~\cite{shotton2013scene}, NRGBD~\cite{azinovic2022neural}, and ScanNet~\cite{dai2017scannet} (Table~\ref{tab:supp_depth_sota}). We report absolute relative error (Abs Rel), complementing the threshold accuracy reported in the main paper. Uni3D achieves the lowest Abs Rel on all four datasets.

\begin{table}[!t]
\centering
\caption{Depth estimation comparison on CO3Dv2, 7-Scenes, NRGBD, and ScanNet. We report absolute relative error (Abs Rel; lower is better).}
\label{tab:supp_depth_sota}
\small
\setlength{\tabcolsep}{4pt}
\renewcommand{\arraystretch}{1.15}
\begin{tabular*}{\columnwidth}{@{\extracolsep{\fill}}l*{4}{c}@{}}
\toprule
& \textbf{CO3Dv2}
& \textbf{7-Scenes}
& \textbf{NRGBD}
& \textbf{ScanNet} \\
\cmidrule(lr){2-2} \cmidrule(lr){3-3} \cmidrule(lr){4-4} \cmidrule(lr){5-5}
\textbf{Method}
& Abs Rel$\downarrow$ & Abs Rel$\downarrow$
& Abs Rel$\downarrow$ & Abs Rel$\downarrow$ \\
\midrule
$\pi^3$ & \second 0.046 & 0.068 & 0.016 & \second 0.035 \\
Depth Anything 3 & 0.080 & 0.069 & 0.015 & 0.046 \\
VGGT-$\Omega$ & 0.059 & \second 0.065 & \second 0.013 & 0.041 \\
Uni3D (ours) & \first 0.040 & \first 0.061 & \first 0.012 & \first 0.031 \\
\bottomrule
\end{tabular*}
\end{table}

\paragraph{Point-map estimation.}
For point-map estimation, we report mean accuracy (Acc.), completeness (Comp.), and normal consistency (NC) on the same four datasets (Table~\ref{tab:supp_pointmap_sota}). Uni3D achieves the lowest Acc. on all four datasets and the lowest Comp. on three, tying with VGGT-$\Omega$ on NRGBD. For NC, $\pi^3$ leads on CO3Dv2, 7-Scenes, and ScanNet, while VGGT-$\Omega$ leads on NRGBD.

\begin{table*}[!t]
\centering
\caption{Point-map estimation comparison on CO3Dv2, 7-Scenes, NRGBD, and ScanNet. Acc., Comp., and NC denote accuracy, completeness, and normal consistency, respectively; all three use mean aggregation. Best and second-best results are highlighted in yellow and light yellow, respectively, with ties receiving the same rank.}
\label{tab:supp_pointmap_sota}
\small
\setlength{\tabcolsep}{3pt}
\renewcommand{\arraystretch}{1.15}
\begin{tabular}{@{}l*{12}{c}@{}}
\toprule
& \multicolumn{3}{c}{\textbf{CO3Dv2}}
& \multicolumn{3}{c}{\textbf{7-Scenes}}
& \multicolumn{3}{c}{\textbf{NRGBD}}
& \multicolumn{3}{c}{\textbf{ScanNet}} \\
\cmidrule(lr){2-4} \cmidrule(lr){5-7} \cmidrule(lr){8-10} \cmidrule(lr){11-13}
\textbf{Method}
& Acc.$\downarrow$ & Comp.$\downarrow$ & NC$\uparrow$
& Acc.$\downarrow$ & Comp.$\downarrow$ & NC$\uparrow$
& Acc.$\downarrow$ & Comp.$\downarrow$ & NC$\uparrow$
& Acc.$\downarrow$ & Comp.$\downarrow$ & NC$\uparrow$ \\
\midrule
$\pi^3$ & \second 0.039 & \second 0.058 & \first 0.630 & \second 0.055 & 0.057 & \first 0.618 & \second 0.024 & 0.023 & \second 0.873 & \second 0.056 & \second 0.063 & \first 0.609 \\
Depth Anything 3 & 0.078 & 0.091 & 0.524 & 0.062 & \second 0.056 & 0.551 & 0.025 & \second 0.022 & 0.687 & 0.068 & 0.079 & 0.538 \\
VGGT-$\Omega$ & 0.041 & 0.069 & \second 0.627 & 0.063 & 0.064 & \second 0.613 & \second 0.024 & \first 0.020 & \first 0.879 & 0.060 & 0.072 & \second 0.607 \\
Uni3D (ours) & \first 0.035 & \first 0.052 & 0.592 & \first 0.052 & \first 0.048 & 0.582 & \first 0.022 & \first 0.020 & 0.748 & \first 0.047 & \first 0.050 & 0.589 \\
\bottomrule
\end{tabular}
\end{table*}

\subsection{Varying the ratio of labeled to unlabeled data}
\label{sec:labeled_ratio}
The controlled experiments in the main paper keep the labeled data fixed and increase the amount of unlabeled video. Here, we keep the full unlabeled MVImgNet dataset~\cite{yu2023mvimgnet} fixed and reduce the labeled CO3Dv2~\cite{reizenstein2021common} training subset from $1/4$ to $1/8$ and $1/16$. We evaluate both reconstruction and novel-view synthesis on the held-out CO3Dv2 test split. The fractions below specify the amount of labeled training data available.

\begin{table}[!t]
\centering
\caption{Varying the amount of labeled data while keeping the full unlabeled MVImgNet dataset fixed. Each fraction denotes the portion of CO3Dv2 training data used for labeled supervision. All variants are evaluated on the same held-out CO3Dv2 test split.}
\label{tab:labeled_ratio}
\small
\setlength{\tabcolsep}{8pt}
\renewcommand{\arraystretch}{1.15}
\begin{tabular}{lccc}
\toprule
\textbf{Labeled CO3Dv2} & $1/4$ & $1/8$ & $1/16$ \\
\midrule
\multicolumn{4}{c}{\textbf{Multi-View Reconstruction}} \\
\midrule
RRA@30$\uparrow$ & 0.875 & 0.736 & 0.650 \\
RTA@30$\uparrow$ & 0.865 & 0.770 & 0.708 \\
MSE$\downarrow$ & 0.399 & 0.528 & 0.587 \\
\midrule
\multicolumn{4}{c}{\textbf{Novel-View Synthesis}} \\
\midrule
PSNR$\uparrow$ & 20.71 & 19.81 & 19.60 \\
SSIM$\uparrow$ & 0.590 & 0.562 & 0.552 \\
LPIPS$\downarrow$ & 0.283 & 0.314 & 0.348 \\
\bottomrule
\end{tabular}
\end{table}

As shown in Table~\ref{tab:labeled_ratio}, reducing the labeled subset lowers performance on both tasks. With $1/8$ labeled CO3Dv2 and unlabeled MVImgNet, novel-view synthesis remains comparable to the unified model trained on $1/4$ CO3Dv2 alone: PSNR is 19.81 versus 19.56, SSIM is 0.562 in both cases, and LPIPS is 0.314 versus 0.319. Camera and geometry accuracy, however, are lower with the smaller labeled subset. These results suggest that unlabeled video can reduce the labeled-data requirement for view synthesis, while explicit geometric supervision remains important for reconstruction.

\subsection{Out-of-domain evaluation}
\label{sec:ood_eval}
We evaluate out-of-domain novel-view synthesis on Mip-NeRF360~\cite{barron2022mipnerf360} using eight reference views and four held-out target views. LVSM~\cite{jin2024lvsm} and RayZer~\cite{jiang2025rayzer} are fine-tuned on the same training data as Uni3D. We also evaluate the feedforward 3D Gaussian Splatting methods YoNoSplat~\cite{ye2026yonosplat} and AnySplat~\cite{jiang2025anysplat} using their released pretrained checkpoints. These two methods use different training data, so their results provide an additional comparison without controlling for the training data.

\begin{table}[!t]
\centering
\caption{Out-of-domain novel-view synthesis on Mip-NeRF360 with eight reference views and four held-out target views. $^\dagger$ denotes methods evaluated using released pretrained checkpoints with different training data. Best and second-best results are highlighted in yellow and light yellow, respectively.}
\label{tab:ood_nvs}
\small
\setlength{\tabcolsep}{8pt}
\renewcommand{\arraystretch}{1.15}
\begin{tabular}{lccc}
\toprule
\textbf{Method} & \textbf{PSNR$\uparrow$} & \textbf{SSIM$\uparrow$} & \textbf{LPIPS$\downarrow$} \\
\midrule
LVSM & 16.24 & 0.374 & 0.608 \\
RayZer & 16.55 & 0.384 & 0.509 \\
YoNoSplat$^\dagger$ & 15.15 & 0.357 & 0.668 \\
AnySplat$^\dagger$ & \second 17.98 & \second 0.516 & \first 0.331 \\
Uni3D (ours) & \first 18.68 & \first 0.566 & \second 0.332 \\
\bottomrule
\end{tabular}
\end{table}

Table~\ref{tab:ood_nvs} shows that Uni3D achieves the highest PSNR and SSIM among the
evaluated methods and outperforms LVSM, RayZer, and YoNoSplat on all three metrics.
Compared with AnySplat, Uni3D achieves better PSNR and SSIM, while its
LPIPS is slightly higher. These results demonstrate generalization to an unseen dataset.

\subsection{Additional visualizations}
\label{vis}
\begin{figure*}[t]
    \centering
    \includegraphics[width=\linewidth,clip]{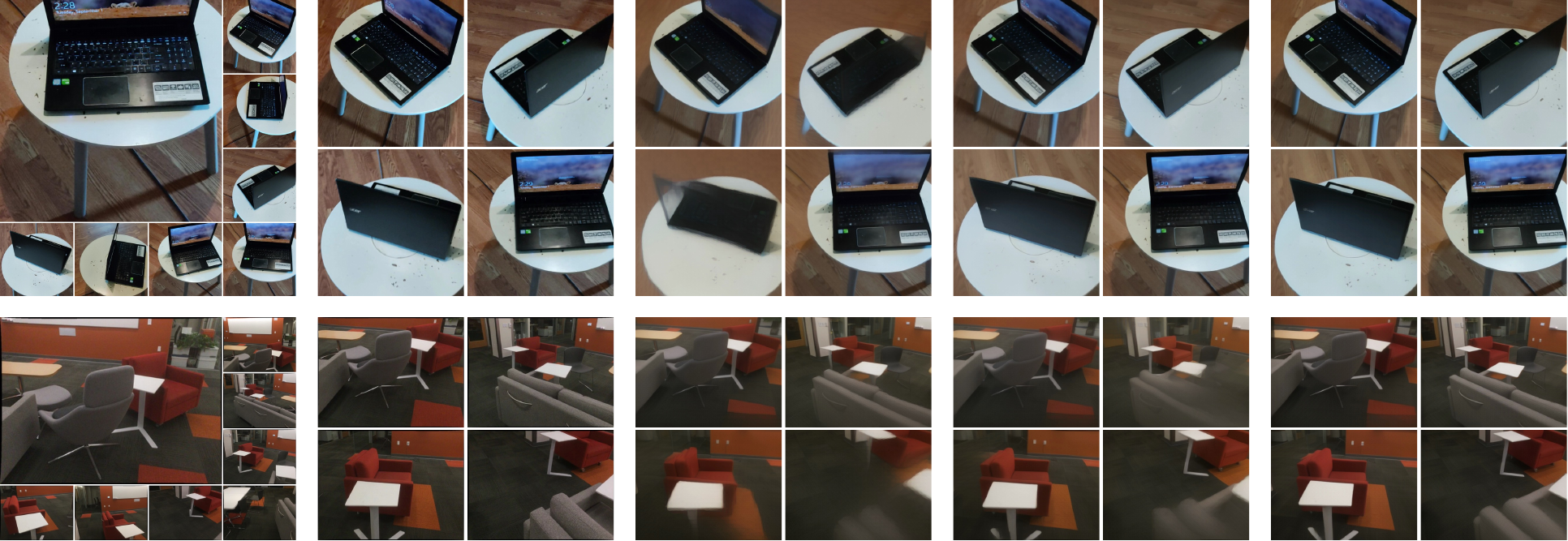}\par
    \vspace{2pt}
    {\small %
    \makebox[\linewidth][l]{%
        \hspace*{0.0944\linewidth}%
        \makebox[0pt][c]{Input Images}%
        \hspace*{0.2028\linewidth}%
        \makebox[0pt][c]{Ground-Truth}%
        \hspace*{0.2028\linewidth}%
        \makebox[0pt][c]{LVSM}%
        \hspace*{0.2028\linewidth}%
        \makebox[0pt][c]{RayZer}%
        \hspace*{0.2028\linewidth}%
        \makebox[0pt][c]{Uni3D}%
    }\par}
    \caption{Qualitative comparison on novel view synthesis. Compared with LVSM and RayZer, Uni3D produces sharper textures and more faithful geometry.}
    \label{fig:comp_sota_nvs}
\end{figure*}

\begin{figure*}
    \centering
    \includegraphics[width=\linewidth,clip]{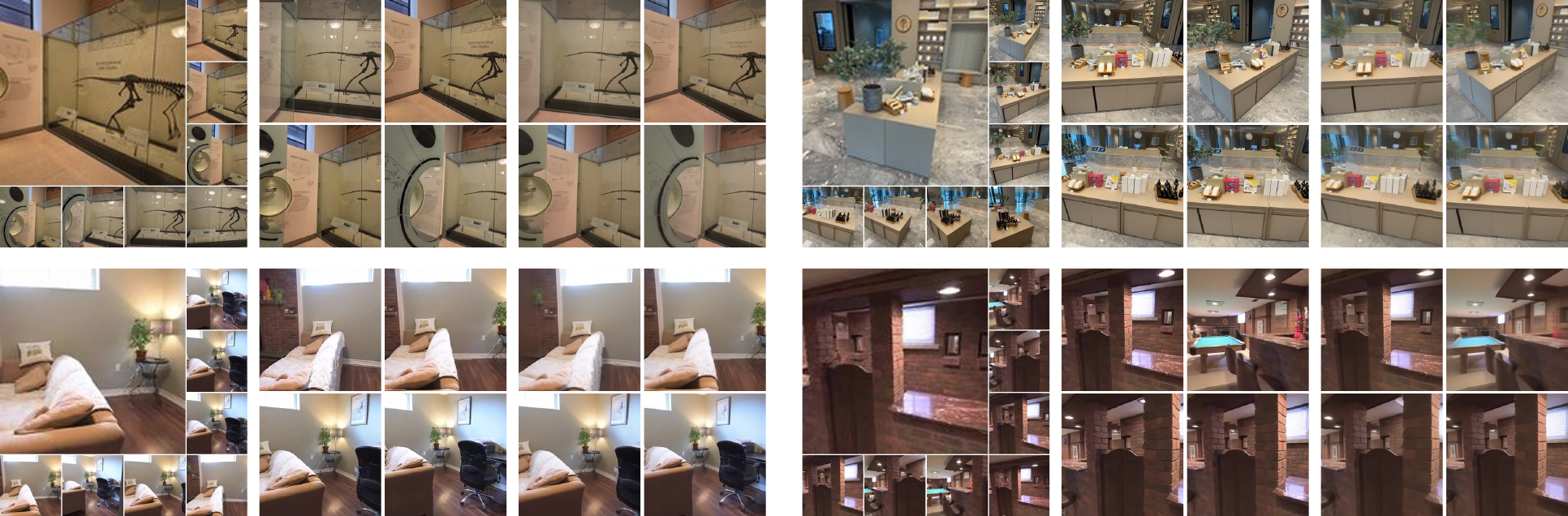}\par
    \vspace{2pt}
    {\small %
    \makebox[\linewidth][l]{%
        \hspace*{0.0788\linewidth}%
        \makebox[0pt][c]{Input Images}%
        \hspace*{0.1654\linewidth}%
        \makebox[0pt][c]{Ground-Truth}%
        \hspace*{0.1653\linewidth}%
        \makebox[0pt][c]{Uni3D}%
        \hspace*{0.1810\linewidth}%
        \makebox[0pt][c]{Input Images}%
        \hspace*{0.1653\linewidth}%
        \makebox[0pt][c]{Ground-Truth}%
        \hspace*{0.1654\linewidth}%
        \makebox[0pt][c]{Uni3D}%
    }\par}
    \caption{Additional novel-view synthesis results of Uni3D on DL3DV (top) and RealEstate10K (bottom).}
    \label{supp_nvs}
\end{figure*}

\begin{figure*}
    \centering
    \includegraphics[width=\linewidth,clip]{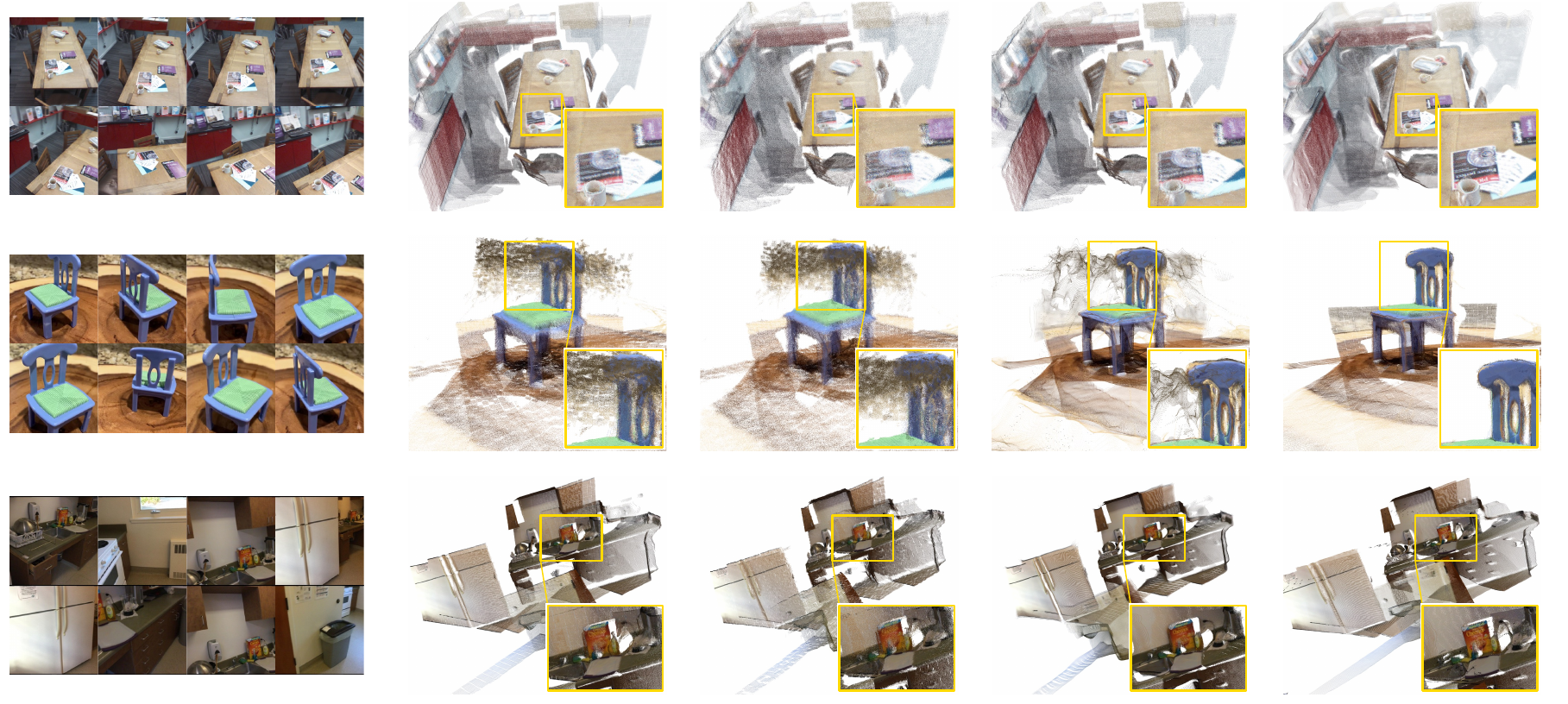}\par
    \vspace{2pt}
    {\small %
    \makebox[\linewidth][l]{%
        \hspace*{0.119\linewidth}%
        \makebox[0pt][c]{Input Images}%
        \hspace*{0.224\linewidth}%
        \makebox[0pt][c]{$\pi^3$}%
        \hspace*{0.186\linewidth}%
        \makebox[0pt][c]{DA3}%
        \hspace*{0.186\linewidth}%
        \makebox[0pt][c]{VGGT-$\Omega$}%
        \hspace*{0.186\linewidth}%
        \makebox[0pt][c]{Ours (Uni3D)}%
    }\par}
    \caption{Additional qualitative comparisons of $\pi^3$, Depth Anything 3 (DA3), VGGT-$\Omega$ and our Uni3D. Yellow boxes and lower-right zoomed insets highlight printed matter on a table, the chair back with surrounding floaters, and a cereal box on the counter (top to bottom).}
    \label{supp_recon}
\end{figure*}

Figure~\ref{fig:comp_sota_nvs} compares Uni3D with LVSM and RayZer on novel-view synthesis.
Figure~\ref{supp_nvs} provides additional novel-view synthesis results on the unlabeled video datasets DL3DV and RealEstate10K.
Figure~\ref{supp_recon} compares reconstruction results with $\pi^3$, Depth Anything 3 (DA3), and VGGT-$\Omega$.

\section{View Synthesis Architecture}
\label{synthesis_arch}

\paragraph{Camera-to-ray encoding.}
The synthesis branch uses an LVSM-style decoder-only Transformer~\cite{jin2024lvsm}. The camera head first maps each target camera token to explicit camera parameters; the camera token itself is not passed to the synthesis decoder. For a predicted camera-to-world pose $(\mathbf{R}_j,\mathbf{t}_j)$ and a camera-coordinate ray direction $\mathbf{q}(u,v)$ at pixel $(u,v)$, we form the Pl\"ucker ray
\begin{equation}
\begin{aligned}
\mathbf{d}_j(u,v) &=
\frac{\mathbf{R}_j\mathbf{q}(u,v)}
{\|\mathbf{R}_j\mathbf{q}(u,v)\|_2},\\
\mathbf{r}_j(u,v) &=
\big[\mathbf{d}_j(u,v)^\top,\,
(\mathbf{t}_j\times\mathbf{d}_j(u,v))^\top\big]^\top.
\end{aligned}
\end{equation}
The camera-coordinate directions are defined on a normalized pixel grid. The resulting $H\times W\times6$ ray map is split into non-overlapping $14\times14$ patches. Each patch is flattened to a 1176-dimensional vector and linearly projected to the decoder width $d_S$, producing $P=HW/14^2$ target ray tokens.

\paragraph{Reference conditioning and decoding.}
We independently project the reference-view geometry features from the shared encoder to width $d_S$ and concatenate them into $\mathbf{G}\in\mathbb{R}^{N_{\mathrm{ref}}P\times d_S}$. For target $j$, its ray tokens $\mathbf{Q}_j\in\mathbb{R}^{P\times d_S}$ are concatenated with $\mathbf{G}$. The sequence $[\mathbf{G};\mathbf{Q}_j]$ is layer-normalized and processed with full self-attention, allowing target ray tokens to attend to all reference geometry tokens. The controlled model uses 12 Transformer blocks of width 512; the pretrained model uses 24 blocks of width 768. Both use query/key normalization, attention head dimension 64, and MLP expansion ratio 4.

Only the output tokens at the target ray positions are decoded to pixels. A LayerNorm--Linear--Sigmoid head maps each token to $3\times14^2$ values, which are rearranged into the target RGB image in $[0,1]$. The predicted point maps are supervised by the reconstruction objective; they are not rasterized to produce the synthesized images.

\paragraph{Multiple targets and asymmetric attention.}
The shared encoder and synthesis decoder use different attention patterns. Within the encoder's global-attention layers, reference tokens attend only to reference views, whereas target tokens can attend to reference views and other target views. Within the synthesis decoder, each target is processed as a separate sequence containing the shared reference features and that target's ray tokens. These sequences are batched for parallel processing, with no attention between different targets inside the decoder.

The encoder mask is applied whenever reference and target images are encoded together, including self-supervised NVS evaluation, where target images are used to infer their camera parameters. Target image patch features are not passed directly to the synthesis decoder, and the reference representation depends only on reference images. For reconstruction-only inference, the encoder receives only the input views.

\paragraph{Dynamic-video extension.}
Following RayDer~\cite{prestel2026rayder}, we add a per-view state token to the encoder and map its output to a 256-dimensional dynamic state. The target state is projected to width $d_S$ and appended as one additional token to the corresponding synthesis sequence. We replace each target state with zeros independently with probability $0.5$ during training and use zero state for default inference. The dynamic-video model also predicts a per-view focal length from the camera token and uses it to construct the camera-coordinate rays. These additions are trained through the same rendering objective without motion annotations.

\section{Reconstruction Loss Details}
\label{recon_loss}
For geometric supervision, we adopt the point-map and camera losses from $\pi^3$. Given annotated reference views, our reconstruction branch predicts a scale-invariant local point map and an affine-invariant camera for each view. The reconstruction loss is the sum of the point-map loss and a weighted camera loss.

\paragraph{Notation.}
For a training scene with $N_\text{ref}$ reference views, the reconstructor predicts, for each view $i \in \{1, \dots, N_\text{ref}\}$:
\begin{itemize}
    \item a per-pixel local point map $\hat{\mathbf{X}}_i \in \mathbb{R}^{H \times W \times 3}$ in the view's own camera coordinate system,
    \item a camera-to-world pose $\hat{\mathbf{T}}_i \in SE(3) \subset \mathbb{R}^{4 \times 4}$.
\end{itemize}
We use $\hat{\mathbf{x}}_{i,j} \in \mathbb{R}^{3}$ to denote the predicted 3D point at pixel index $j$ of view $i$, and $\mathbf{x}_{i,j}$, $z_{i,j}$, $\mathbf{T}_i$ to denote the corresponding ground-truth point, depth, and pose.

\paragraph{Point map loss.}
Predicted point maps are scale-invariant: they are correct only up to a single global scale factor shared across all views of a scene. We resolve this ambiguity at training time by solving for the optimal scale $s^{\ast}$ that minimizes the depth-weighted $L_1$ distance between predicted and ground-truth points,
\begin{equation}
s^{\ast} = \arg\min_{s} \sum_{i=1}^{N_\text{ref}} \sum_{j=1}^{H \times W} \frac{1}{z_{i,j}} \| s \hat{\mathbf{x}}_{i,j} - \mathbf{x}_{i,j} \|_1,
\end{equation}
solved with the closed-form ROE solver of MoGe~\cite{wang2025moge}. The point-map reconstruction loss is then
\begin{equation}
\mathcal{L}_\text{point} = \frac{1}{3 N_\text{ref} H W} \sum_{i=1}^{N_\text{ref}} \sum_{j=1}^{H \times W} \frac{1}{z_{i,j}} \| s^{\ast} \hat{\mathbf{x}}_{i,j} - \mathbf{x}_{i,j} \|_1.
\end{equation}
The depth-weighting term $1 / z_{i,j}$ down-weights distant points whose absolute errors scale with depth, focusing supervision on near-camera geometry where 3D recovery is most reliable.

\paragraph{Camera pose loss.}
Predicted camera poses are \emph{affine-invariant}: they are correct only up to a global similarity transform applied to all views. To compute the loss without designating a reference view, we supervise relative poses between every pair of views. For each ordered pair $(i, k)$, define the relative pose
\begin{equation}
\mathbf{T}_{i \to k} = \mathbf{T}_k^{-1} \mathbf{T}_i, \qquad \hat{\mathbf{T}}_{i \to k} = \hat{\mathbf{T}}_k^{-1} \hat{\mathbf{T}}_i,
\end{equation}
and decompose it into rotation $\mathbf{R}_{i \to k}$ and translation $\mathbf{t}_{i \to k}$ components. The rotation loss is the geodesic angle between predicted and ground-truth rotations,
\begin{equation}
\mathcal{L}_\text{rot} = \frac{1}{N_\text{ref}^2} \sum_{i,k} \arccos \!\left( \frac{\mathrm{tr}(\hat{\mathbf{R}}_{i \to k}^\top \mathbf{R}_{i \to k}) - 1}{2} \right).
\end{equation}
The translation loss is a Huber loss on relative translation directions, normalized by the median ground-truth translation magnitude $\bar{t}$ to make the loss scale-invariant:
\begin{equation}
\mathcal{L}_\text{trans} = \frac{1}{N_\text{ref}^2} \sum_{i,k} \mathrm{Huber} \!\left( \frac{\hat{\mathbf{t}}_{i \to k}}{\bar{t}}, \frac{\mathbf{t}_{i \to k}}{\bar{t}} \right).
\end{equation}
Computing the loss over relative pose pairs (rather than absolute poses anchored to a reference view) is what makes the camera supervision permutation-equivariant over the reference views.

\paragraph{Combined reconstruction loss.}
The full reconstruction loss combines the point and camera terms with fixed scalar weights:
\begin{equation}
\mathcal{L}_\text{rec} = \mathcal{L}_\text{point} + \lambda_\text{rot} \mathcal{L}_\text{rot} + \lambda_\text{trans} \mathcal{L}_\text{trans}.
\end{equation}
We use the $\pi^3$ default weights $(\lambda_\text{rot}, \lambda_\text{trans}) = (1.0, 1.0)$ throughout, and do not retune for our setup.

\end{document}